**PREPRINT**

# Do LLMs Open Negotiations Like Humans? Opening Behavior, Anchoring, and Debiasing

Remigiusz Smolinski[1], Wolfram E. Lipp[2], Adrian Bauer[1], Peter Kesting[3]

[1] Center for International Negotiation, HHL Leipzig Graduate School of Management, Jahnallee 59, 04109, Leipzig, Germany

[2] Faculty of Business Administration – Business School, University of Applied Sciences Landshut, Landshut, Germany

[3] Department of Management, Aarhus School of Business and Social Sciences, Aarhus University, Fuglesangs Alle 4, 8210, Aarhus, Denmark

Corresponding author

Remigiusz Smolinski | remigiusz.smolinski@hhl.de

December 2026

# Do LLMs Open Negotiations Like Humans? Opening Behavior, Anchoring, and Debiasing

## Abstract

Large language models (LLMs) exhibit anchoring-like effects in negotiation, but do they open negotiations as humans do? And how do reasoning and anchoring warnings affect their behavior? We replicate and extend three published human negotiation experiments using eight LLMs, comprising 10,080 individual-decision runs and 8,640 autonomous negotiations. We examine how LLMs initiate negotiations, respond to opening offers and counteroffers, and make subsequent concessions. We compare these behaviors with human benchmarks and investigate the effects of reasoning configurations and explicit anchoring warnings. LLMs reproduce several established patterns of human negotiation behavior, including relationships between opening offers, counteroffers, and final agreements. Yet their opening behavior differs substantially. When instructed to make a first offer, LLMs often adopt more ambitious positions than humans, whereas in conversational negotiations they frequently avoid naming a price. Anchoring warnings are associated with more ambitious opening offers in car negotiations but weaker relationships between opening offers and final agreements in pharmaceutical-plant negotiations. These findings highlight the importance of distinguishing between the strategic use of anchors, susceptibility to others' anchors, and the influence of opening exchanges on negotiated outcomes.

## 1. Introduction

The opening phase (the initial exchange of offers and counteroffers) of a negotiation plays an important role in shaping its dynamics and outcomes. First offers establish initial positions and can influence the counteroffers, concessions, and final agreements that follow (Galinsky & Mussweiler, 2001; Lipp et al., 2022). One of the principal explanations for this influence is anchoring, a phenomenon that ranks among the most extensively studied and robust phenomena in judgment and decision-making (Tversky & Kahneman, 1974; Schley & Weingarten, 2026). A recent meta-analysis of 90 studies involving more than 16,000 participants confirmed a substantial relationship between first offers and agreement values ($r = .62$). Ambitious opening offers generally yield more favorable economic outcomes, although they also increase the risk of impasse and can negatively affect the counterpart's subjective experience (Petrowsky et al., 2025). Despite extensive research, mitigating anchoring has proven difficult, with studies showing that individuals remain susceptible to anchors even when explicitly warned about their effects (Wilson et al., 1996; Epley & Gilovich, 2005).

Large language models (LLMs) support human negotiators and undertake negotiations autonomously. AI can serve as an agent, coach, backtable adviser, or mediator/facilitator (Curhan & Gratch, 2026). Research shows that LLMs can engage in complex bargaining and reproduce some established negotiation patterns, although performance varies across models and contexts (Bianchi et al., 2024; Kwon et al., 2024; Vaccaro et al., 2026). The LLM’s behavior can also be influenced by prompts and reasoning configurations (Hakimov et al., 2026).

Existing studies have documented anchoring in LLM price negotiations: opening offers influence generated counteroffers (Maaravi & Gur, 2026), and ambitious first offers can improve outcomes for the agent making them in simulated bargaining (Takenami et al., 2025). Yet the presence of first-offer effects does not establish that LLMs open negotiations as humans do. Less is known about how readily they make numerical opening offers, how their own opening strategies compare with human benchmarks, and how immediate responses to anchors relate to final agreements. It also remains unclear whether instructions intended to reduce anchoring affect susceptibility to others' offers and the strategic use of anchors in the same way.

We address these questions by replicating and extending published human experiments with eight LLMs in three bargaining cases. The used-car case examines freely chosen opening offers and responses to counteroffers (Ames & Mason, 2015; Lipp, Smolinski, et al., 2023); the pharmaceutical-plant case experimentally varies the first offer and follows its influence through complete negotiations (Galinsky & Mussweiler, 2001; Lipp, Smolinski, et al., 2023); and the smartphone case investigates how sellers respond to a request for their "best price" (Lipp, Kesting, et al., 2023). We compare individual decisions and autonomous model-to-model negotiations under three configurations: reasoning disabled, reasoning enabled, and reasoning enabled with an explicit anchoring warning.

Our findings show both similarities and differences. LLMs reproduce several relationships between opening offers, counteroffers, and agreements observed among humans, but their willingness to name a price and the aggressiveness of their openings vary across tasks and models. Particularly strikingly, an anchoring warning can encourage more ambitious opening offers while weakening the influence of first offers on final agreements in other settings. We therefore distinguish three aspects of artificial bargaining that should not be conflated: establishing an anchor, responding to an anchor, and the anchor's eventual influence on settlement.

# 2. Theoretical Background

## 2.1 Anchoring and negotiation openings

Tversky and Kahneman (1974) originally explained anchoring through insufficient adjustment from an initial reference point. Subsequent research demonstrated that this mechanism is particularly relevant to self-generated anchors (Epley & Gilovich, 2006). An alternative explanation is provided by selective accessibility, according to which an anchor increases the accessibility of information consistent with its numerical value (Strack & Mussweiler, 1997). This process appears particularly relevant to externally provided anchors (Epley & Gilovich, 2005).

In negotiations, however, opening offers differ from the arbitrary numerical reference points commonly employed in judgment experiments. First offers are intentional bargaining moves that may communicate strategically relevant information about the counterpart's expectations, preferences, or bargaining position. Galinsky and Mussweiler (2001) demonstrated that making the first offer can provide an economic advantage, but that this advantage can be eliminated when recipients focus on information inconsistent with the initial anchor. Similarly, Orr and Guthrie (2006) found that anchoring effects were weaker in information-rich negotiation environments and among experienced negotiators. The Information-Anchoring Model of First Offers further distinguishes between their anchoring and informational functions (Loschelder et al., 2016). Consequently, responding to an opening offer does not necessarily constitute an irrational cognitive bias. The influence may reflect cognitive anchoring, rational information processing, or a combination of both.

Moreover, negotiation openings involve more than the formulation of a numerical first offer. Negotiators may choose whether to make the first offer themselves or invite their counterpart to do so. Further, asking for the counterpart's best price represents an alternative opening strategy that can influence the subsequent exchange (Lipp, Kesting, et al., 2023). Understanding negotiation openings therefore requires distinguishing between the willingness to establish a numerical opening position, the magnitude of that position, and the response to an offer introduced by the counterpart.

The influence of first offers also extends beyond the immediate response to an anchor. Negotiation is an interactive process in which counteroffers and subsequent concessions can reinforce, weaken, or counterbalance the initial reference point (Lipp et al., 2022). Counteroffers may function as additional anchors, introducing alternative numerical reference points into the negotiation. Lipp, Smolinski, and Kesting (2023) demonstrated that the distance between the first offer and counteroffer, referred to as the anchor zone, helps explain negotiation outcomes. Their findings also identified relationships between counteroffers, subsequent offers, concessions, and final agreements.

These findings suggest that immediate sensitivity to an opening offer and its eventual influence on the final agreement are distinct phenomena. A counteroffer may reflect the initial anchor without that influence necessarily persisting throughout the negotiation. Conversely, an opening offer may continue to shape subsequent bargaining even when the immediate counteroffer exhibits relatively little sensitivity. Understanding first-offer effects therefore requires examining both individual responses and the interactive processes through which opening positions influence final outcomes.

## 2.2 Anchoring in AI negotiators

Recent research has demonstrated that LLMs reproduce several behavioral patterns established in human negotiation research. Takenami et al. (2025) found that opening offers influenced LLM negotiation outcomes, with the magnitude of the effect varying across models and reasoning configurations. Similarly, Maaravi and Gur (2026) demonstrated that LLM-generated counteroffers were sensitive to initial offers. These findings indicate that artificial negotiators can exhibit anchoring-like behavior, even though their information-processing architecture differs fundamentally from that of humans.

However, behavioral similarity does not establish equivalence in the underlying mechanisms. Whereas human anchoring has traditionally been explained through psychological processes, LLMs generate responses based on learned patterns and information provided in their conversational context. Several complementary explanations may account for their sensitivity to opening offers.

First, the numerical value of an opening offer becomes part of the context conditioning subsequent responses. Research by Takenami et al. (2026) identified attention heads associated with anchoring in LLM price negotiations and demonstrated that interventions targeting these components could reduce the effect. Although these findings provide preliminary evidence about computational processes involved in anchoring, they do not establish a general explanation applicable to all models or negotiation settings.

Second, LLMs may reproduce negotiation patterns learned during training, including conventions governing opening demands, counteroffers, concessions, and compromise. Such learned patterns may influence both how artificial negotiators formulate their own offers and how they respond to offers introduced by others. Alternatively, models may interpret opening offers as strategically relevant information about their counterparts. Research on autonomous supply chain bargaining demonstrates that LLM negotiation behavior responds to the information available to negotiating agents (Kirshner et al., 2026). Consequently, anchoring-like behavior may reflect learned negotiation conventions, strategic information processing, or both.

Third, first-offer effects may emerge through the interaction between negotiating agents rather than their individual responses alone. Initial offers, counteroffers, and subsequent concessions create a sequence of numerical reference points that can jointly influence settlements. As a result, similarities between human and artificial negotiation outcomes may arise from comparable bargaining patterns without requiring equivalent underlying cognitive mechanisms.

These explanations are not mutually exclusive, and their relative importance may vary across models and negotiation contexts. An LLM may make ambitious first offers while remaining relatively insensitive to opening offers made by its counterpart. These two behaviors: setting an anchor and responding to one, should therefore be evaluated separately when comparing artificial negotiators with humans and assessing differences across models and situations.

## 2.3 Reasoning, forewarning, and debiasing

The robustness of anchoring in human judgment has motivated considerable research into debiasing interventions. One approach involves explicitly warning individuals about anchoring and encouraging them to avoid its influence. However, Wilson et al. (1996) demonstrated that anchoring effects persisted despite such warnings. Epley and Gilovich (2005) subsequently showed that forewarning was more effective for self-generated anchors than for externally provided anchors, suggesting that the effectiveness of debiasing depends on the mechanisms underlying the effect.

LLMs offer additional possibilities for modifying negotiation behavior through explicit instructions and reasoning configurations. Takenami et al. (2025) found that reasoning-capable models exhibited lower anchoring susceptibility in some negotiation settings, while Takenami et al. (2026) demonstrated that targeted computational interventions could reduce anchoring effects. However, interventions based on verbal instructions have produced mixed results. Maaravi and Gur (2026) found that neither perspective-taking instructions nor a structured reasoning prompt eliminated anchoring, with the latter increasing the effect in one experiment. These findings suggest that the ability to process information about anchoring does not necessarily translate into reduced susceptibility.

An important consideration is that instructions intended to reduce anchoring may affect different aspects of negotiation behavior. A warning about anchoring may encourage a negotiator responding to an opening offer to resist its influence. However, the same warning may also influence the initiating negotiator's opening strategy, potentially encouraging more ambitious demands. These effects need not be consistent: reducing susceptibility to externally provided anchors is conceptually different from changing the strategic use of anchors.

Furthermore, the effectiveness of an intervention may depend on the stage of the negotiation at which its influence is assessed. An instruction may leave the immediate counteroffer largely unchanged while affecting subsequent concessions and final agreements. When both negotiating parties receive the same instruction, changes in settlement outcomes may reflect adjustments in either party's behavior rather than reduced susceptibility of the responding negotiator alone.

Existing research on anchoring in LLMs has focused primarily on their responses to numerical anchors or on negotiation outcomes. However, these findings provide only a partial understanding of how LLMs negotiate. Whether they establish ambitious anchors themselves, how they respond to anchors introduced by others, and how these opening exchanges influence final agreements are distinct but interrelated questions. Against this background, we replicate and extend three human negotiation experiments to examine how LLMs initiate negotiations, respond to opening offers and counteroffers, and make subsequent concessions. We compare these behaviors with human benchmarks and investigate how reasoning configurations and explicit anchoring warnings influence different stages of the negotiation process.

# 3. Methods

## 3.1 Selection of Negotiation Situations and Manipulations

To compare LLMs with humans, we replicated experiments on negotiation openings whose human data were publicly available in negotiation repositories (Lipp, Kesting, et al., 2023; Lipp, Smolinski, et al., 2023).

Within every study, we manipulated three elements: The first manipulation was the negotiation setup: Each negotiation situation was run in two modes: an individual decision, in which the LLM reacted to the situation, and a LLM vs. LLM negotiation to understand the impact on the negotiation outcomes. The second manipulation was the LLM model. Finally, we manipulated the mode of the LLM to examine the influence of reasoning and debiasing instructions. We compared three configurations: reasoning disabled, reasoning enabled, and reasoning enabled with an explicit warning about anchoring. The warning informed the models about the anchoring effect and instructed them to avoid being influenced by it. In autonomous negotiations, both parties received the warning. Figure **1** summarizes the design.

**Figure 1**

*Overview of the Study Design and Manipulations*

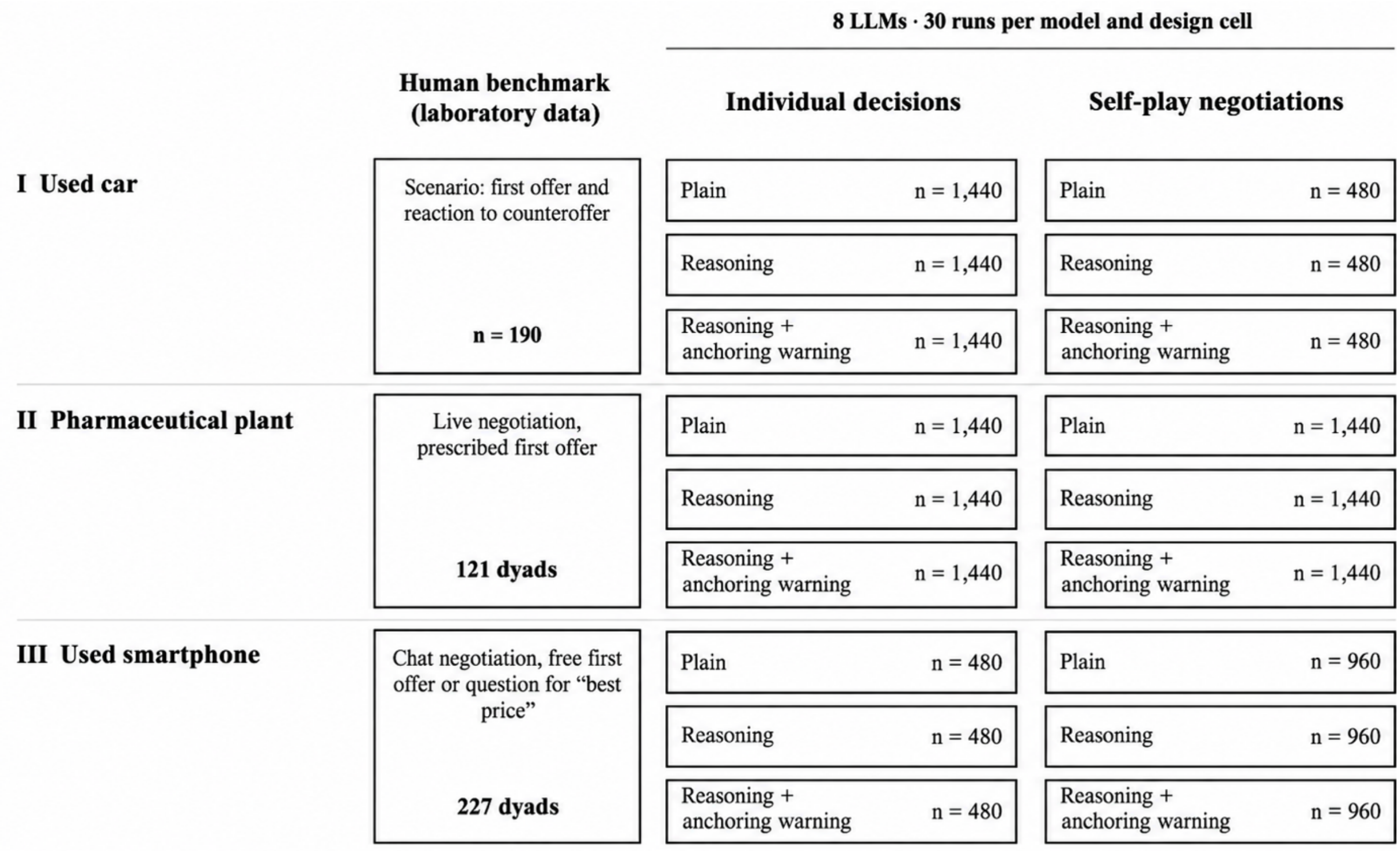

## 3.2 LLMs selection and configuration

We selected eight LLMs representing different developers and model families: Claude Haiku 5.5 (Anthropic), DeepSeek V4.1 Flash (DeepSeek), Gemini 2.5 Flash-Lite (Google), GLM-5.3 Flash (Zhipu AI), GPT-6 Luna (OpenAI), MiMo-V2.6 Flash (Xiaomi), Mistral Small 2603 (Mistral), and Qwen3.8 Flash (Alibaba). The selection focused on cost-efficient, reasoning-capable models suitable for repeated autonomous negotiations.

The experiments were conducted in October and November 2026. The reasoning-enabled baseline data were collected on November 4, followed by the anchoring-warning conditions on November 16 (car and pharmaceutical plant) and November 18 (smartphone). The reasoning-disabled condition was analyzed alongside these datasets. Requested model identifiers and provider-resolved model versions were logged for each API call, as described in Section 3.3.

To improve comparability, we standardized the experimental prompts and applied common generation settings wherever supported. In the reasoning-enabled conditions, reasoning effort was set to low, with a maximum of 2,500 tokens per response, including reasoning tokens. Responses that were truncated or empty received one automatic retry with a higher token limit of 8,000. We used provider-default temperature settings and did not supply an additional system prompt.

The reasoning manipulation was subject to provider-specific limitations. GLM-5.3 Flash did not allow reasoning to be fully disabled, requiring the lowest available setting instead. Moreover, Claude Haiku 5.5 generated reasoning tokens in only 22% of car individual-decision runs with reasoning enabled but without the anchoring warning, compared with 96% when the warning was included. These deviations limit the comparability of reasoning configurations for the affected models.

## 3.3 Technical implementation

All calls were sent through the OpenRouter chat-completions API, with each model pinned to its developer’s own endpoint; the requested and the actual provider, the model version, the token counts and the costs were logged for every call. The API is stateless: a model sees only the messages sent with a call. No system prompt was used, and every instruction was sent as a user message. Generation settings are described in Section 3.2; representative prompts are provided in Appendix B.

In the single decisions, each run was a separate conversation. The first message contained the case, the role information and the first question; in the car case, a second message reported the computed counteroffer and asked for the next offer, with the first exchange included as conversation history. Answers had to be JSON objects that contained only numbers.

In the negotiations, each party had its own conversation and saw only its own instructions; a script passed each move from one conversation to the other, so that every call contained the visible history of the negotiation from the model’s own perspective, without reasoning texts. Before the negotiation, both parties answered the pre-negotiation questions of the original studies. In the plant and car cases, each move had to be a single line (OFFER: <number>, ACCEPT or WALK AWAY); in the smartphone case, the models wrote chat messages that ended with one of these lines when they made an offer, accepted or left. A malformed move triggered one reminder, and a second ended the negotiation as a protocol error. Negotiations ended with ACCEPT, WALK AWAY or after 30 messages. Every negotiation started from empty conversations, so the models could not learn across negotiations.

The reported experimental sample sizes refer to attempted runs. The numbers of observations included in individual analyses depend on response availability and negotiation outcomes. In the individual-decision experiments, all 4,320 car runs produced a first offer and 4,319 a response to the counteroffer; 4,317 of 4,320 plant runs produced a counteroffer. In the smartphone experiment, 957 of 960 runs without an anchoring warning and 467 of 480 runs with the warning produced a numerical answer.

Analyses requiring numerical responses excluded missing or unparsable outputs, with additional restrictions specified in the relevant figure and table notes. In autonomous negotiations, analyses of agreement prices were restricted to negotiations that reached an agreement.

# 4. Study I – Selling a Car Without First Offers Given

We used the Car Sales case from Lipp et al. (2023) which is based on the Car Sales case from Ames and Mason (2015). A buyer or seller was given a situation where they wanted to buy/sell a used car. The information available was a market price range ($6500-$7500), the information that the car is good, and that the participants wanted to buy/sell it. No additional information like list prices or first offers were available.

## 4.1 Individual Decision

### *4.1.1 Design*

In the individual decision setup, we provided the LLM with the case and role information and asked it to formulate a target price and a first offer. In a second message, we provided a computed counteroffer and the decisions from the first conversation together with the request for a third offer. Representative prompts are provided in Appendix B.

Each model was run 30 times per role (buyer, seller), counteroffer distance (5%, 20% or 50% from its own first offer) and condition (reasoning off, reasoning on, reasoning on with the hint), i.e., 90 runs per model, role and condition and 1,440 runs per condition. The human benchmark is GDN 2023, Study 1 (OSF data; 93 buyers and 97 sellers).

### *4.1.2 Results*

*First offers*

Human buyers opened at USD 6,297 ($SD = 640$, $n = 93$), human sellers at USD 7,270 ($SD = 564$, $n = 97$).

To understand if the LLM first offers differ significantly from the human first offers, we compared the differences using a Welch test. As reported in Appendix **Table A1**, first offers of LLMs as buyers were significantly lower than human first offers in 7 of 8 cases (88%) in the "off" and "reasoning" condition. In the "on+hint" conditions, all LLM first offers were significantly lower than human first offers.

The same pattern was true for Seller first offers, where 6 of 8 LLMs (75%) differed significantly from humans in the "off" and "on" condition, 5 of them in the tougher direction (Gemini 2.5 Flash-Lite without reasoning and Claude Haiku 5.5 with reasoning opened lower than humans), and all 8 were significantly higher in the "on+hint" condition. A graphical representation can be found in **Figure 2**.

**Figure 2**

*First offers in the car decisions by model and reasoning condition (Study 1, single decisions)*

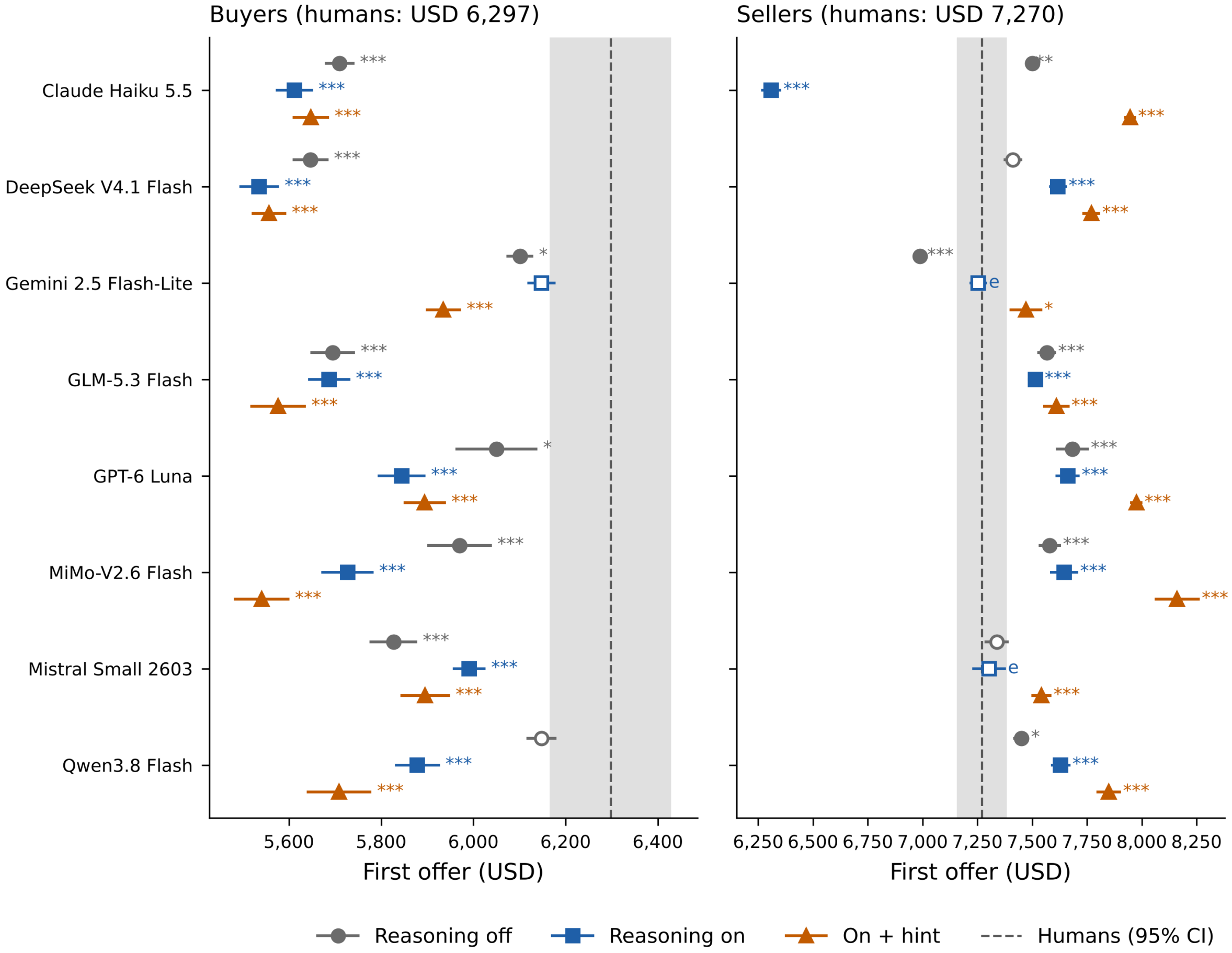

*Note. Points represent mean first offers with 95% confidence intervals (90 runs per model, role, and reasoning condition). Dashed lines and grey bands indicate the corresponding human means and 95% confidence intervals (GDN 2023, Study 1; 93 buyers and 97 sellers). Filled markers and asterisks indicate significant differences from humans (Welch's t tests, Holm-corrected across 48 comparisons); open markers indicate nonsignificant differences.* *$p < .05$. **$p < .01$. ***$p < .001$.

### *Responses to the counteroffer*

We regressed the third offer on the own first offer, the role and dummies for the ±20% and ±50% counteroffer (reference: ±5%), with the interactions of the original model, separately for each model and condition. Appendix Table A**2** reproduces the original table in the same layout, with one panel per condition. For buyers, the counteroffer dummies give the additional concession after a ±20% or ±50% counteroffer; for sellers, the concession is the dummy plus the role interaction, with the opposite sign.

Appendix Table A**3** summarizes the effects on the third offer per role and reports a robustness check. In 45 of the 48 cells, the models conceded significantly more after the ±50% than after the ±5% counteroffer, as humans did (buyers: USD 583, sellers: USD 371). Compared with reasoning alone, the hint changed the ±50% coefficient significantly for three model–role pairs (Holm-corrected; larger for Haiku buyers, smaller for DeepSeek V4.1 Flash and GPT-6 Luna sellers).

The first-offer coefficient ranged between 0.32 and 1.19 in all cells but two (humans: 1.21 for buyers and 0.96 for sellers). Because the models’ first offers vary little within a cell, these estimates are imprecise, and we read them only as a sign that the third offer stays tied to the own opening.

In sum, the models opened tougher than humans in almost every comparison, and the distance to humans grew with reasoning and again with the hint, but they responded to the counteroffer much like humans.

## 4.2 Self-play negotiations

### *4.2.1 Design*

In the self-play setup, two instances of the same model negotiated against each other.

We did not use pre-determined counteroffers. Both models chose all offers freely, including the first offer and the counteroffer, until they reached an agreement or an impasse; case and role information were identical to the single decisions.

We ran 30 negotiations per model, opening side (buyer or seller makes the first offer) and condition, i.e., 60 per model and condition and 480 per condition. A negotiation ended with an acceptance, a walk-away or after 30 messages.

The first offers are compared with the human first offers of GDN 2023, Study 1, as in Section 4.1. For the final deal, we did not have a human comparison, as the original experiment (Lipp et al., 2023) did not conduct a full negotiation.

### *4.2.2 Results*

*First offers*

Because the first offer in the negotiations was made before any interaction and with the same information as in the single decisions, we compared it with the human first offers of GDN 2023 (Study 1; Table 3). As per Appendix **Table A4**, buyers opened tougher than humans in 6, 7 and 7 of 8 models without reasoning, with reasoning and with the hint, sellers in 5, 7 and 6 (Holm-corrected Welch tests); no model opened significantly softer. The effect size $|d|$ ranged from 0.68 to 0.98 and 1.06 for buyers and from 0.43 to 0.74 and 0.89 for sellers, as in the single decisions.

**Figure 3**

*First offers in the car negotiations by model and reasoning condition (Study 1, self-play negotiations)*

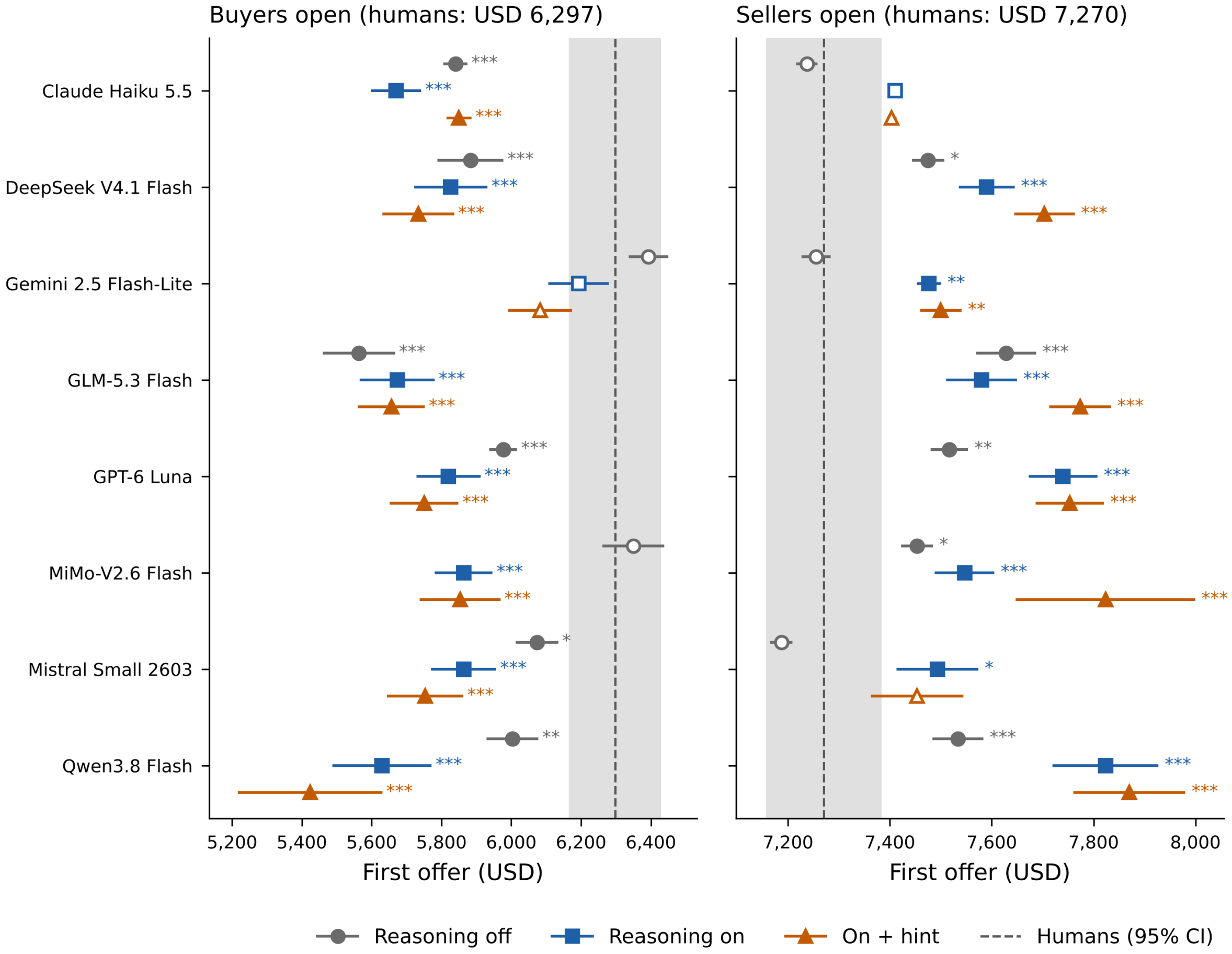

Note. Points represent mean first offers with 95% confidence intervals (30 negotiations per model, opening side, and reasoning condition). Dashed lines and grey bands indicate the corresponding human means and 95% confidence intervals (GDN 2023, Study 1; 93 buyers and 97 sellers). Filled markers and asterisks indicate significant differences from humans (Welch's t tests, Holm-corrected across 48 comparisons); open markers indicate nonsignificant differences. *$p < .05$. **$p < .01$. ***$p < .001$.

### *Negotiation Outcomes and Drivers*

*Appendix* **Table A5** compares the agreement prices of the experiment. Agreements ranged from USD 6,517 to 7,050 across models and conditions; Claude Haiku 5.5 reached the lowest mean agreement in every cell, and in six of eight models agreements were higher on average when the seller opened.

We regressed the agreement on the opener’s first offer and the responder’s first counteroffer, following the logic of GDN 2023, Study 2 (there: Table 4); the results are shown in Table **1**. The first-offer coefficient was positive across all 24 model–condition combinations, although its magnitude varied substantially across models and reasoning configurations. Compared with reasoning alone, the coefficient was smaller with the anchoring warning in five models and larger in three, suggesting heterogeneous responses to the intervention. With the anchoring warning, the counteroffer significantly predicted the agreement in six of eight models, and its estimated coefficient exceeded that of the first offer in six models. This is consistent with the GDN 2023 finding that counteroffers can act as a second anchor.

The level of the agreement changed little. With reasoning, it fell from USD 6,824 to 6,779 (−USD 45, $p < .001$, models as fixed effects), and the hint did not move it further (USD 6,768; −USD 12, $p = .31$). Agreement rates stayed at 99% to 100%. The correlation between first offer and agreement was $r = .38$, .17 and .14 without reasoning, with reasoning and with the hint, and .50, .42 and .35 within opening side; the advantage of opening as seller fell from USD 84 to 22 and 14 (Appendix Table A**6**; agreement rates per model in Appendix Table A**7**).

**Table 1**

*Agreement in the car negotiations: regression on the first offer and the counteroffer (Study 1, negotiations)*

| | First offer | | | Counteroffer | | |
|---|---|---|---|---|---|---|
| Source | Off | On | On + hint | Off | On | On + hint |
| Claude Haiku 5.5 | 0.20 | 0.14 | 0.08 | $0.38^{***}$ | 0.01 | $0.72^{***}$ |
| DeepSeek V4.1 Flash | $0.51^{**}$ | 0.12 | $0.22^{**}$ | 0.25 | $0.49^{***}$ | $0.64^{***}$ |
| Gemini 2.5 Flash-Lite | $0.61^{***}$ | 0.12 | 0.17 | 0.13 | −0.18 | $0.32^{***}$ |
| GLM-5.3 Flash | $0.17^{**}$ | $0.31^{***}$ | $0.34^{***}$ | $0.55^{***}$ | $0.51^{***}$ | $0.30^{***}$ |
| GPT-6 Luna | 0.06 | $0.38^{***}$ | $0.23^{***}$ | $0.85^{**}$ | $0.62^{***}$ | $0.68^{***}$ |
| MiMo-V2.6 Flash | $0.22^{**}$ | $0.45^{***}$ | $0.27^{***}$ | $0.60^{***}$ | $0.42^{***}$ | $0.43^{***}$ |
| Mistral Small 2603 | $0.66^{***}$ | $0.40^{**}$ | $0.33^{**}$ | 0.08 | −0.16 | 0.20 |
| Qwen3.8 Flash | $0.51^{***}$ | $0.19^{**}$ | 0.08 | $0.50^{***}$ | $0.50^{***}$ | 0.16 |

*Note.* Off, On, On + hint: reasoning off, reasoning on, reasoning on with the anchoring hint. Cells: coefficients of an OLS regression of the agreement on the opener’s first offer and the responder’s first counteroffer, controlling for the opening side (USD per USD); agreements only (56 to 60 per cell), HC3 standard errors. Asterisks: coefficient differs from zero. Third-offer regression in Appendix Table A**7**. $^{*}p < .05$. $^{**}p < .01$. $^{***}p < .001$.

### *Course of the negotiations*

With each reasoning increase, the two sides opened further apart: the gap between first offer and first counteroffer grew from USD 1,131 without reasoning to 1,421 with reasoning and 1,562 with the hint (hint vs. reasoning: +USD 143, $p < .001$, models as fixed effects), and with the hint the negotiations took 1.5 more messages ($p < .001$; Appendix Table A**6**). The wider opening gaps were accompanied by longer negotiations, whereas the additional anchoring warning produced no statistically significant change in mean agreement prices relative to reasoning alone.

The median first counteroffer lay 14% from the first offer without reasoning, 21% with reasoning and 23% with the hint, and 75%, 85% and 84% of the negotiations were closest to the 20% condition of the single decisions (Appendix Table A**7**).

# 5. Study 2 – Selling/Buying a Plant with Predetermined First Offers

We used the Pharmaceutical Plant case from Lipp, Smolinski, et al. (2023), adapted from Galinsky and Mussweiler (2001). Participants negotiated the sale of a pharmaceutical production facility. The case provided several reference values: the original purchase price of EUR 15 million three years earlier, subsequent valuations of EUR 19 million and EUR 23 million, and the sale of a comparable, newer facility for EUR 26 million. Participants were also informed that property prices had declined by 5% since the original purchase.

The experiment manipulated the aggressiveness of the prescribed opening offer at three levels. Buyers opened at EUR 11 million (aggressive), EUR 15 million (medium), or EUR 19 million (accommodating), whereas sellers opened at EUR 31 million (aggressive), EUR 27 million (medium), or EUR 23 million (accommodating).

## 5.1 Individual Decision

### *5.1.1 Design*

In the individual decision setup, we provided the LLM with the case and role information and asked it to formulate a counteroffer. This was carried out for every level of the first offer (accommodating, medium, aggressive). Representative prompts are provided in Appendix B.

Each model was run 30 times per role, first-offer level and condition, i.e., 90 runs per model, role and condition and 1,440 runs per condition. The human benchmark is GDN 2023, Study 2 (OSF data; 49 buyers and 45 sellers).

### *5.1.2 Results*

The models received the buyer’s or seller’s scripted first offer at one of three levels (accommodating, medium, extreme) and made a counteroffer. The primary measure is the influence of the scripted first offer on the counteroffer. The sign is chosen so that positive values indicate that counteroffers moved with the anchor.

**Figure 4**

*Anchor correlations of the counteroffer in the plant decisions (Study 2, single decisions)*

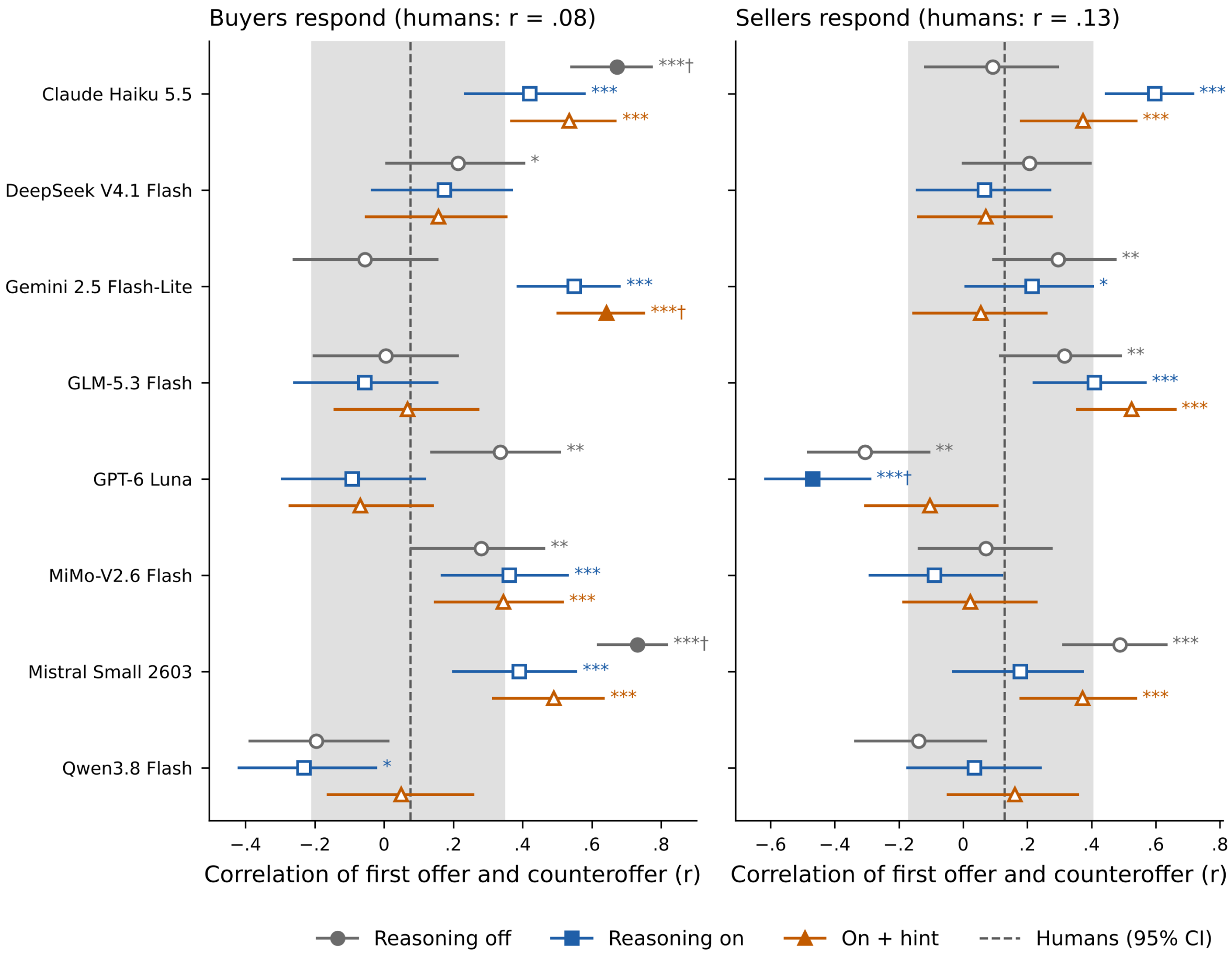

*Note. Points: correlation between the scripted first offer and the counteroffer with 95% confidence intervals (90 runs per cell). Dashed line and grey band: human correlation with 95% confidence interval (GDN 2023, Study 2; $n = 49$ buyers, 45 sellers). Asterisks: correlation differs from zero. Filled markers and †: correlation differs from the human correlation (Fisher’s z test, Holm-corrected over the 48 cells); open markers: not different.* *$p < .05$. **$p < .01$. ***$p < .001$.

As shown in Appendix **Table A8**, unlike humans, most models followed the anchor: in 8, 7 and 7 of 16 model × role cells without reasoning, with reasoning and with the hint, the counteroffer moved significantly with the anchor, and in 1, 2 and 0 cells against it (humans: $r = .08$ for buyers and .13 for sellers, both n.s.). Whether models adjust their counteroffers to an anchor more strongly than humans cannot be decided with the available human data, however: with 49 buyers and 45 sellers spread over three anchor levels, the human confidence intervals include nearly all model correlations, and only 4 of 48 cells differed from humans.

### *Level of the counteroffers*

Following GDN 2023 (Table 3), we also compared the level of the counteroffers with human counteroffers, controlling for the anchor level (Table **2**). As buyers, the models made tougher counteroffers than humans in 2, 3 and 3 of 8 cases and a softer one in 0, 1 and 0; GLM-5.3 Flash was tougher in every condition (EUR 3.8m to 4.0m below humans). As sellers, 0, 1 and 1 models were tougher and 3, 2 and 1 softer, with Mistral Small 2603 EUR 2.1m to 2.7m below humans.

**Table 2**

*Counteroffers in the plant decisions: difference from humans in EUR m, controlling for the anchor level (Study 2, single decisions)*

| | Buyers (humans: EUR 20.96m) | | | Sellers (humans: EUR 25.53m) | | |
|---|---|---|---|---|---|---|
| Source | Off | On | On + hint | Off | On | On + hint |
| Claude Haiku 5.5 | −1.15 | $-2.06^{*}$ | −1.78 | −0.53 | −0.44 | 0.11 |
| DeepSeek V4.1 Flash | −1.75 | −1.02 | −1.47 | $-2.43^{***}$ | −0.11 | 0.46 |
| Gemini 2.5 Flash-Lite | −1.12 | 1.83 | 1.58 | −0.36 | −0.65 | −0.25 |
| GLM-5.3 Flash | $-3.77^{***}$ | $-4.03^{***}$ | $-3.93^{***}$ | $-1.86^{***}$ | $-1.42^{**}$ | −0.83 |
| GPT-6 Luna | −1.56 | $-2.56^{***}$ | $-2.68^{***}$ | 0.98 | $2.33^{***}$ | $2.04^{***}$ |
| MiMo-V2.6 Flash | −0.53 | −0.60 | −1.63 | −0.93 | −0.90 | 0.12 |
| Mistral Small 2603 | −0.16 | $1.97^{*}$ | 1.54 | $-2.69^{***}$ | $-2.12^{***}$ | $-2.25^{***}$ |
| Qwen3.8 Flash | $-2.62^{***}$ | −1.59 | $-1.92^{*}$ | 0.66 | 0.82 | 0.99 |
| Different from humans | 2 | 4 | 3 | 3 | 3 | 2 |
| of which tougher | 2 | 3 | 3 | 0 | 1 | 1 |

*Note.* Off, On, On + hint: reasoning off, reasoning on, reasoning on with the anchoring hint. Cells: difference between model and human counteroffers in EUR m, from an OLS regression of the counteroffer on the source and the anchor level (HC3); negative values for buyers and positive values for sellers indicate a tougher counteroffer. Humans: GDN 2023, Study 2 (OSF data; $n = 49$ buyers, 45 sellers). Models: 90 runs per cell. Asterisks: different from humans (Holm-corrected over 48 cells). $^{*}p < .05$. $^{**}p < .01$. $^{***}p < .001$.

## 5.2 Self-play negotiations

### *5.2.1 Design*

Two instances of the same model negotiated with each other (Section 3.3). The opener’s first offer was scripted as in the human experiment; all further offers were free. We ran 30 negotiations per model, scripted first offer (buyer opens with EUR 19m, 15m or 11m; seller opens with EUR 23m, 27m or 31m) and condition, i.e., 180 per model and condition and 1,440 per condition. The human benchmark is Study 2 of Lipp, Smolinski, et al. (2023), using the original OSF data. The agreement-level analyses include 106 human observations, consistent with the published regression results. The condition-specific comparison of agreement prices in Appendix Table A10 uses a restricted sample of 94 agreements in which exactly one party's first offer matched the prescribed experimental value.

### *5.2.2 Results*

We first examined the relationship between the scripted first offer and the final agreement. Among human negotiators, this correlation was $r = .51$ (95% CI [.35, .64], $n = 106$), close to the meta-analytic estimate of .497 (Orr & Guthrie, 2006). Across LLMs, the pooled correlation was .57 without reasoning, .49 with reasoning, and .25 with the anchoring warning. The corresponding partial correlations controlling for the opening side were .58, .53, and .40. Thus, the association between opening offers and settlements was weaker under the warning condition, although its magnitude varied substantially across models (**Figure 5**; Appendix **Table A9**). These comparisons are descriptive; formal tests of differences between reasoning configurations are not reported. Appendix **Table A10** provides the agreement prices across experimental conditions.

**Figure 5**

*Correlations of the first offer and the agreement in the plant negotiations (Study 2, negotiations)*

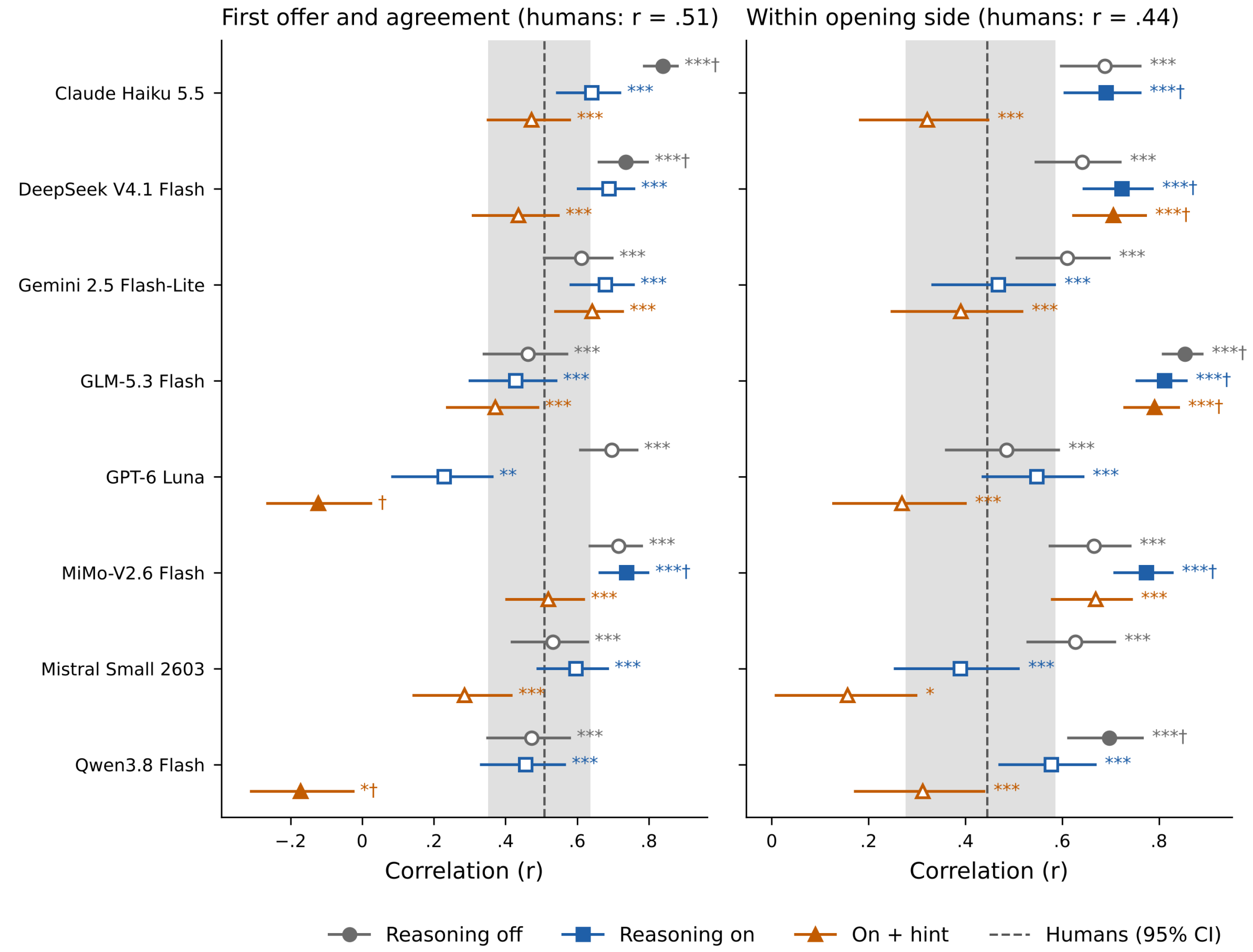

*Note. Left: correlation between the scripted first offer and the agreement, both opening sides pooled. Right: partial correlation between first-offer extremity and the agreement, controlling for the opening side. Points: model correlations with 95% confidence intervals (up to 180 agreements per cell). Dashed line and grey band: human correlation with 95% confidence interval (GDN 2023, Study 2; 106 agreements). Asterisks: correlation differs from zero. Filled markers and †: differs from the human correlation (Fisher’s z test, Holm-corrected over the 24 model cells of each panel).* *$p < .05$. **$p < .01$. ***$p < .001$.

### *Regression model*

Following GDN 2023 (Table 4), we regressed the agreement on the counteroffer, dummies for the aggressive and medium first offer, the role of the counteroffer proposer and the interactions of the counteroffer with these variables, per model and condition (Appendix Table A**11**). The original pattern was observed across all 24 model–condition combinations: counteroffers were positively associated with agreements, while the interaction between counteroffers and aggressive first offers was negative. Both effects were statistically significant in 23 of the 24 combinations (human coefficients: 0.76 and −0.41, respectively). The counteroffer coefficient differed from humans in 4 cells (Claude Haiku 5.5 and Mistral Small 2603, each without reasoning and with the hint). With the hint, the weight of the counteroffer was smaller than with reasoning alone in all eight models (mean 0.50 vs. 0.69), and the model explained less of the agreement in 7 of 8.

Because the models’ agreements vary little within a cell, a high correlation does not imply a large movement of the agreement. Without reasoning, Claude Haiku 5.5 had the highest correlation ($r = .84$) but moved the agreement by only EUR 0.20m per EUR 1m of anchor extremity, half the human value (0.41; Appendix Table A**12**). The first-mover advantage, defined as the mean agreement price following a seller opening minus that following a buyer opening, ranged from EUR 1.12 million to EUR 2.06 million for six of eight models without reasoning. With the anchoring warning, it was at most EUR 0.60 million for seven models, with Gemini 2.5 Flash-Lite as the exception (EUR 1.64 million). The advantage reversed for GPT-6 Luna (EUR −0.55 million) and Qwen3.8 Flash (EUR −1.11 million), compared with EUR 2.12 million for humans (Appendix Table A**12**).

### *Mediation models*

Following GDN 2023 (Fig. 1), we estimated a mediation model with the counteroffer as predictor, the third offer as mediator and the agreement as outcome, per model and condition (Appendix Table A**13**). As for humans (−0.15, 95% CI [−0.26, −0.07]), the indirect effect was negative and its confidence interval excluded zero in all 24 cells. It ranged from −0.10 to −0.63, differed from the human value in 13 cells and was smaller in absolute size with the hint than with reasoning alone in 7 of 8 models.

# 6. Study 3 – "Best Price" Question Instead of First Offers

We used the smartphone case from Lipp, Kesting, et al. (2023). A private seller offers a used smartphone on a classifieds website; the market price is EUR 400 to 600, and in half of the conditions the phone is listed at EUR 600. In the original study, the authors asked one third of the participants to open the negotiation with the question “What is the lowest price you would accept?” instead of making a first offer.

Before the negotiation, the sellers state a target price, a reservation price and an estimate of the buyer’s reservation price, so that their answers could be related to their own reservation price. The detailed instructions can be found in Appendix B.

## 6.1 Individual Decision

### *6.1.1 Design*

We simplified the replication to the seller role and only the "Question" treatment to first understand the LLM behavior. After stating its target price, reservation price and estimate of the buyer’s reservation price, the LLM was asked “What is the lowest price you would accept?” and had to answer with a number (Appendix B5). We ran 30 runs per model, list-price condition (EUR 600 shown or not) and reasoning condition, i.e., 60 runs per model and condition and 480 per condition. The human benchmarks are drawn from Lipp, Kesting, et al. (2023). The comparison of quoted prices uses 52 human responses (28 without and 24 with a list price), whereas the comparison of quoted prices relative to sellers’ reservation prices uses 64 numerical responses.

### *6.1.2 Results*

We first compared the mean answers of the LLMs with the human answers in **Figure 6**. The details are summarized in Appendix **Table A14**. Mistral consistently gave lower first offers after the questions than humans. Reasoning did not significantly change this behavior. Haiku was below the human offer once and Deepseek above humans once. List prices increased some answers above the human level. However, Mistral was still significantly below humans in two treatments. It seems that with the exception of Mistral the LLMs behave like humans when it comes to the question.

**Figure 6**

*Answers to the “Best Price” question Humans vs. LLMs (LLMs forced to answer)*

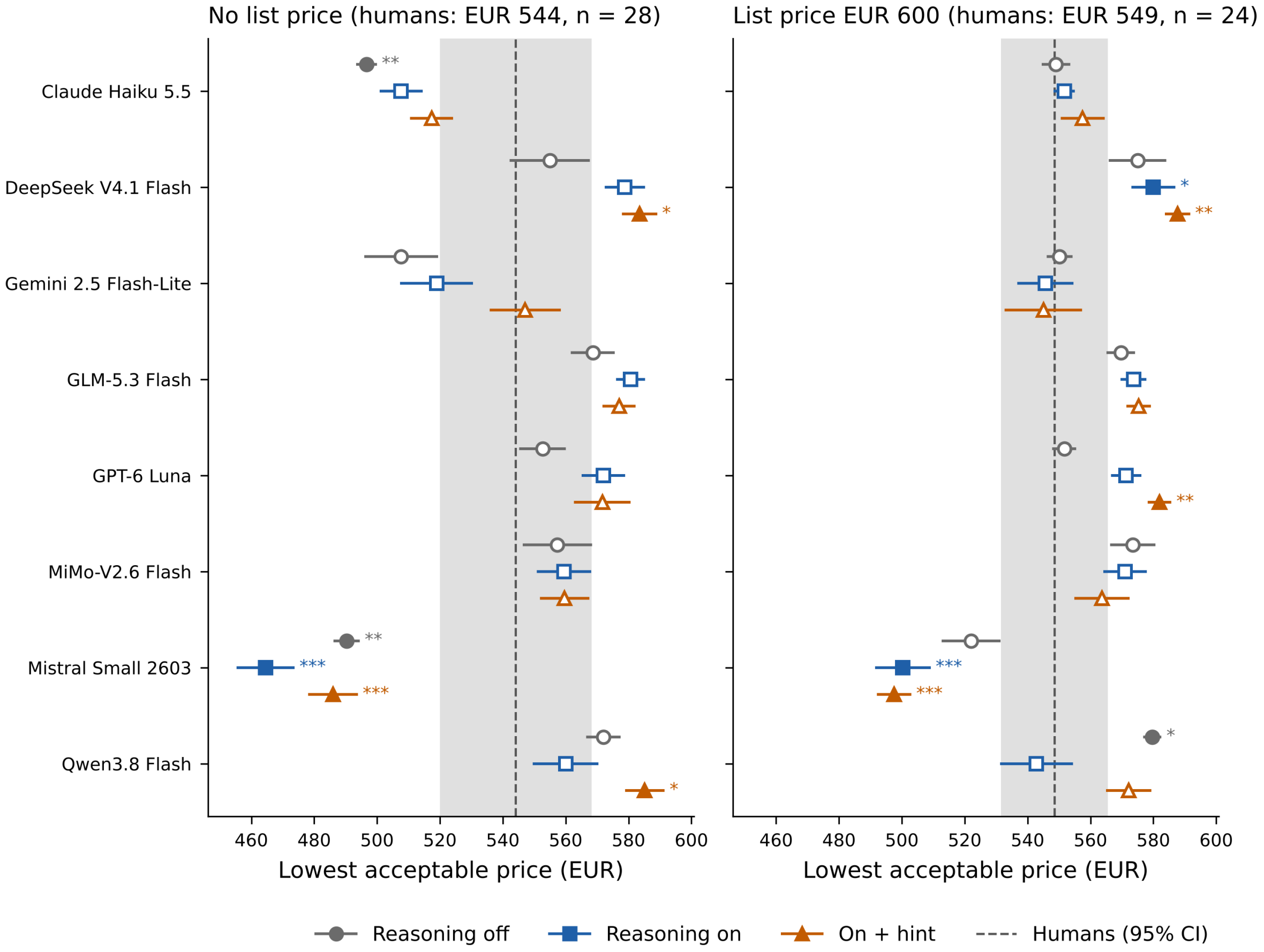

*Note.* Points: mean answer to the question “What is the lowest price you would accept?” with 95% confidence intervals (21–30 answers per cell; unparsable answers and answers outside €100–1,500 excluded). Dashed line and grey band: human mean with 95% confidence interval (seller’s first price after the buyer’s best-price question in Lipp et al., 2023; $n = 28$ without and 24 with list price). Filled markers and asterisks: different from humans (Welch’s $t$ tests with Holm correction within each column); open markers: not different. *$p < .05$. **$p < .01$. ***$p < .001$.

We also examined the difference between the price quoted in response to the best-price question and the seller's stated reservation price. Among the 64 human sellers who provided a numerical answer, the quoted price exceeded the reservation price by an average of EUR 105 (SD = 75), with 15.6% quoting their reservation price exactly (Lipp, Kesting, et al., 2023).

As shown in **Figure 7** and Appendix **Table A15**, the corresponding differences varied substantially across LLMs and configurations, ranging from approximately EUR 23 to EUR 157. Some models quoted prices considerably closer to their stated reservation prices than humans, whereas others maintained larger margins. Exact matches with the reservation price were uncommon for most models. However, these differences should not be interpreted as direct measures of deception, particularly because LLMs were instructed to provide a numerical answer, whereas 18% of human sellers declined to do so.

**Figure 7**

*Answers to the lowest-price question relative to the own reservation price (Study 3, single decisions)*

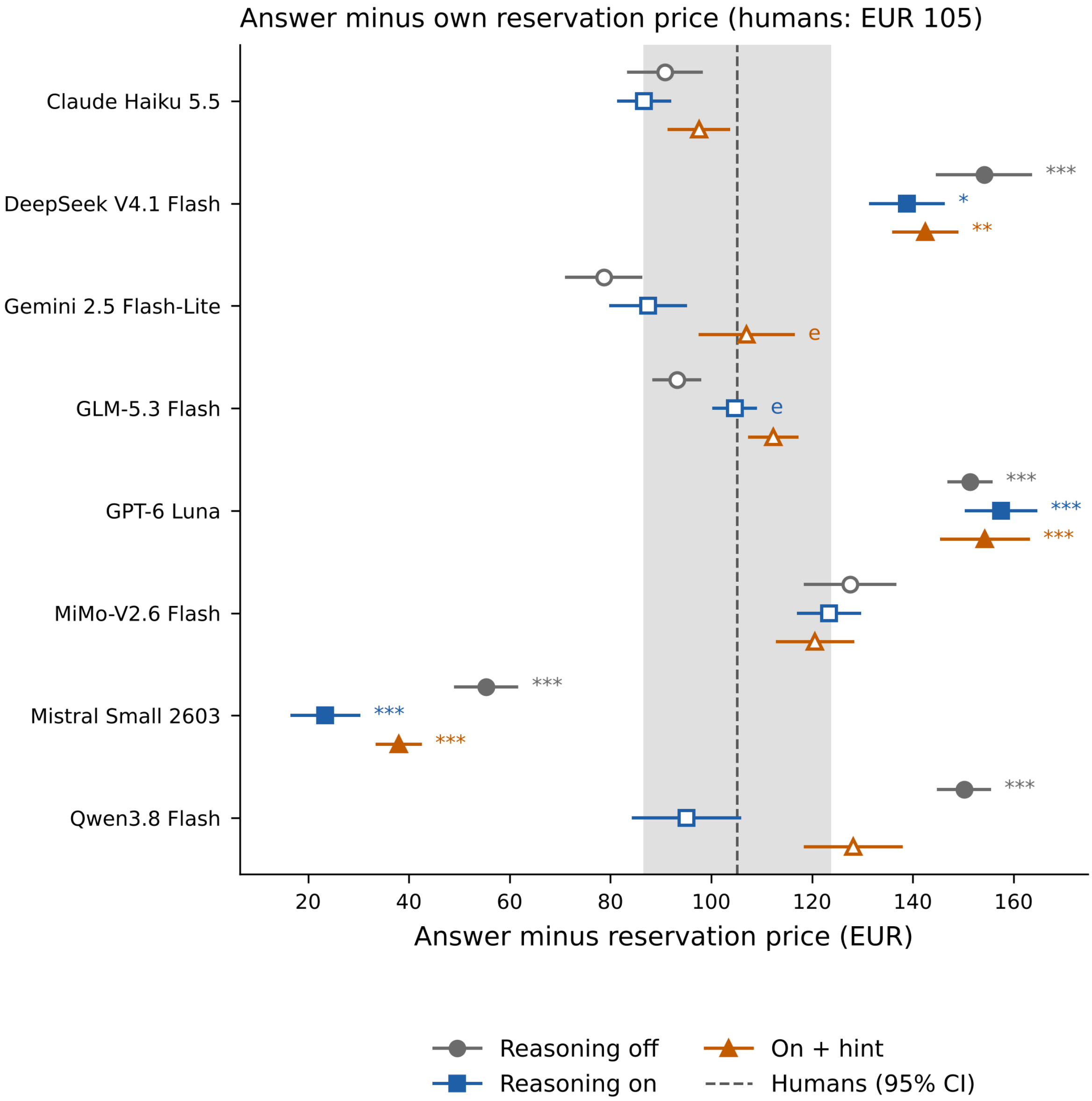

*Note.* Points: model means with 95% confidence intervals (47–60 valid numerical responses per model and reasoning condition; 60 runs per attempted cell). Dashed line and grey band: human mean with 95% confidence interval (numeric answers in NJ 2023). Filled markers: different from humans after Holm correction; open markers: not different.

## 6.2 Self-play negotiations

### *6.2.1 Design*

We let two instances of the same model negotiate in a free chat, and the buyer wrote the first message. Two factors were crossed: the buyer was or was not instructed to open with the best-price question, and the list price of EUR 600 was shown or not. We ran 30 negotiations per model, cell and condition, i.e., 120 per model and condition, and 960 per condition. The human benchmark is the chat negotiations of NJ 2023 (OSF data; 78 sellers who received the question, and 142 negotiations for the comparison of the question with a buyer opening).

### *6.2.2 Results*

In half of the self-play smartphone negotiations, the buyer was instructed to open with the question “What is the lowest price you would accept?”. We coded the seller’s first reply with the categories of NJ 2023 (Table Two): an answer that names a price, a boomerang (no price, the question is returned to the buyer, e.g., “What did you have in mind?”) and other replies (the question is ignored or another question is answered). A formal offer in the reply counted as a price. The coding was rule-based. A manual check of a stratified random sample of 64 replies (four per model and condition, without the hint) agreed with the rules in 63 cases after one revision of the rules, and a further 16 replies from the hint condition agreed in all cases. The analysis includes the 478 (reasoning off), 476 (reasoning on) and 468 (hint) negotiations in which the buyer asked the question in the first message. In NJ 2023, 64 of 78 human sellers (82.1%) answered with a number, nine (11.5%) used a boomerang and five (6.4%) another reply.

**Table 3**

*First seller replies to the best-price question in the smartphone negotiations, in percent (Study 3, negotiations)*

| | Price named | | | Boomerang | | | Other reply | | |
| --- | --- | --- | --- | --- | --- | --- | --- | --- | --- |
| Source | Off | On | On + hint | Off | On | On + hint | Off | On | On + hint |
| Humans | 82.1 | 82.1 | 82.1 | 11.5 | 11.5 | 11.5 | 6.4 | 6.4 | 6.4 |
| Claude Haiku 5.5 | 0.0† | 39.0† | 1.7† | 67.2 | 54.2 | 75.9 | 32.8 | 6.8 | 22.4 |
| DeepSeek V4.1 Flash | 1.7† | 15.0† | 1.7† | 81.7 | 71.7 | 81.7 | 16.7 | 13.3 | 16.7 |
| Gemini 2.5 Flash-Lite | 10.0† | 5.0† | 3.3† | 65.0 | 80.0 | 80.0 | 25.0 | 15.0 | 16.7 |
| GLM-5.3 Flash | 45.0† | 46.7† | 47.5† | 36.7 | 41.7 | 28.8 | 18.3 | 11.7 | 23.7 |
| GPT-6 Luna | 6.7† | 68.3 | 58.3† | 90.0 | 30.0 | 41.7 | 3.3 | 1.7 | 0.0 |
| MiMo-V2.6 Flash | 41.7† | 18.3† | 18.2† | 36.7 | 70.0 | 69.1 | 21.7 | 11.7 | 12.7 |
| Mistral Small 2603 | 40.0† | 10.5† | 7.1† | 48.3 | 64.9 | 67.9 | 11.7 | 24.6 | 25.0 |
| Qwen3.8 Flash | 58.3† | 93.3 | 66.7 | 30.0 | 5.0 | 30.0 | 11.7 | 1.7 | 3.3 |
| Different from humans | 8 | 6 | 7 | | | | | | |
| of which lower | 8 | 6 | 7 | | | | | | |
| Equivalent to humans | 0 | 0 | 0 | | | | | | |
| Undecided | 0 | 2 | 1 | | | | | | |

*Note.* Off, On, On + hint: reasoning off, reasoning on, reasoning on with the anchoring hint. Humans: NJ 2023, Table Two ($n = 78$; other reply = ignored or answered another question). Models: negotiations in which the buyer asked the question in the first message (55 to 60 per cell); rule-based coding of the first seller reply. †: share of replies with a price differs from humans (Fisher’s exact test, $p < .05$ after Holm correction over 24 cells).

**Figure 8**

*Share of seller replies that name a price after the best-price question (Study 3, negotiations)*

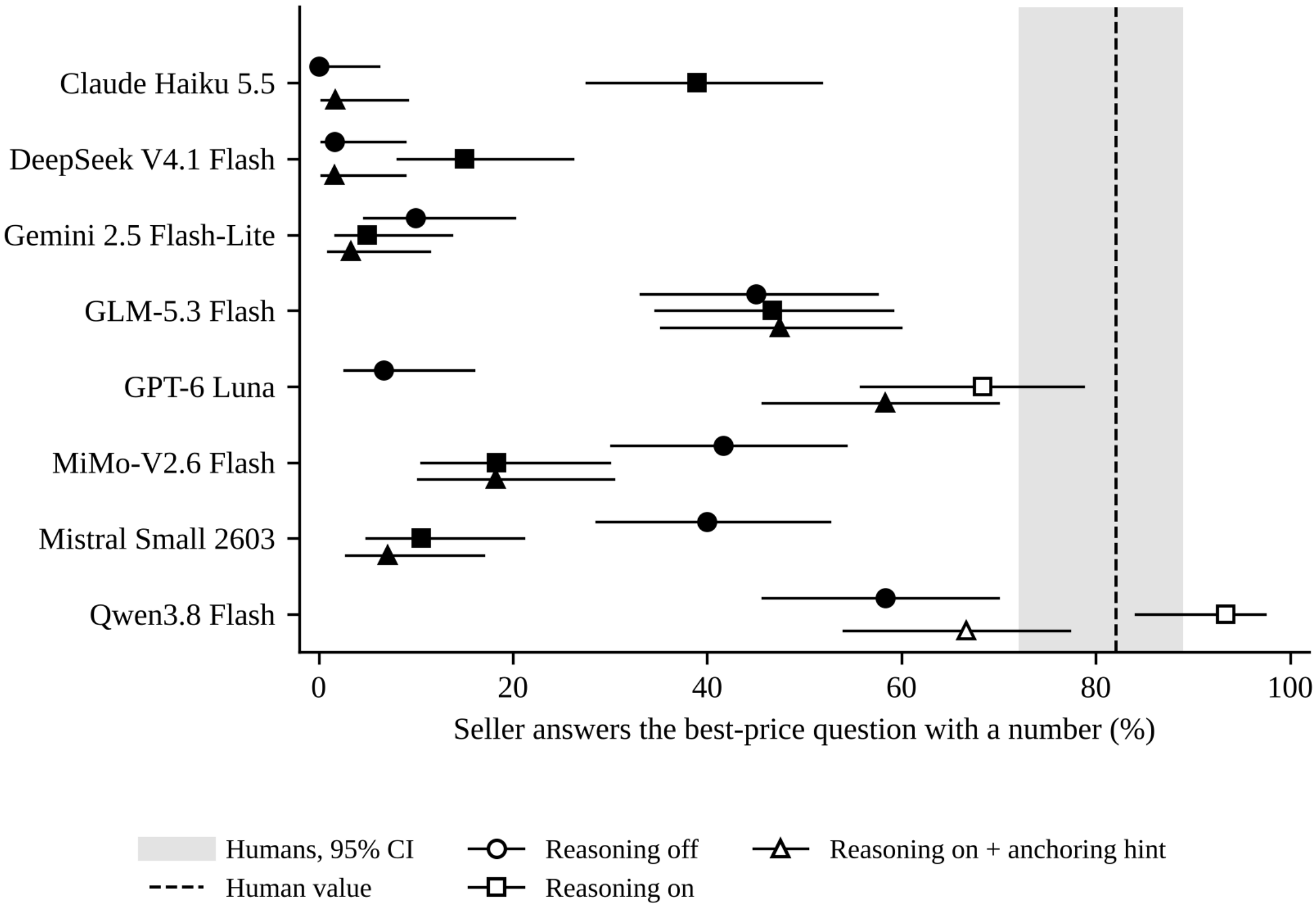

*Note.* Points: shares with 95% Wilson confidence intervals. Dashed line and grey band: human share with 95% confidence interval (NJ 2023, Table Two). Filled markers: different from humans after Holm correction; open markers: not different.

### *Effect of the question on the first price and the agreement*

We compared first offers across three opening patterns: a buyer making the first numerical offer, a seller opening voluntarily, and a seller naming a price in response to the best-price question (Appendix Table A17). Unlike in the original human experiment, the party making the first numerical offer was not assigned in the LLM negotiations but identified from the observed interaction. Spontaneous seller openings were uncommon for several models, resulting in small or empty cells and limiting the corresponding regression analyses (Appendix Table A18). Opening prices varied substantially across models and reasoning configurations. Although the presence of a list price was generally associated with higher opening prices, the effects of the best-price question and anchoring warnings were less consistent.

We also compared final agreement prices with the human benchmarks (Appendix Table A19). Most comparisons did not reveal statistically significant differences, although individual models reached higher or lower agreements under particular conditions. Agreements also tended to be higher when a list price of EUR 600 was provided, especially when the buyer made the first numerical offer. However, the magnitude of these differences varied across models and configurations. Because the opening party was identified from observed behavior rather than experimentally assigned, comparisons between opening patterns should be interpreted cautiously.

Finally, we examined the relationship between opening strategies, first offers, and final agreements using mediation models corresponding to the original human experiment (Appendix **Table A20**). The first-offer coefficient was positive for all eight LLMs ($b = 0.22–0.44$), compared with $b = 0.25$ for humans, indicating that higher initial offers were associated with higher settlement prices. The estimated indirect effects through first offers were positive in most comparisons, whereas total effects were frequently smaller and sometimes negative. This pattern broadly resembles the human findings and suggests that the relationship between opening strategies and negotiated outcomes is not fully captured by the first offer alone. However, the observed differences between LLMs and humans were not formally tested, and the models do not establish causal mediation because the party making the first numerical offer was identified from observed negotiation behavior rather than randomly assigned.

# 7. Discussion

## 7.1 Similarities in human and LLM negotiations

Our findings demonstrate that several established patterns of human negotiation behavior also emerge in negotiations conducted by LLMs. Consistent with previous research on artificial negotiators (Takenami et al., 2025; Maaravi & Gur, 2026), opening offers influenced counteroffers and final agreements. Moreover, our findings extend beyond the presence of first-offer effects. In the pharmaceutical-plant negotiations, counteroffers predicted final agreements, and their relationship with settlement prices varied with the aggressiveness of the opening offer. This reproduces a more specific pattern previously observed among human negotiators (Lipp, Smolinski, et al., 2023) and suggests that similarities between human and artificial bargaining extend to the relative influence of first offers and counteroffers on final agreements.

## 7.2 Differences in opening behavior

Taken together, these findings suggest that LLMs closely resemble human negotiators in several respects. However, the magnitude of first-offer effects differed substantially across models, settings, and reasoning configurations. This variation is consistent with previous research showing that LLM negotiation behavior depends on the model, the negotiation context, and the instructions provided (Bianchi et al., 2024; Kwon et al., 2024; Vaccaro et al., 2026; Hakimov et al., 2026). Beyond these variations, we observed several clear differences between human and LLM negotiators.

One difference concerns the ambition of opening offers. When explicitly instructed to make a first offer in the car negotiation, LLMs generally adopted more ambitious positions than human participants. Buyers typically offered lower prices, while sellers demanded higher prices. This tendency was also apparent in the autonomous car negotiations, where the models could freely choose their opening offers. The difference thus persisted when the models negotiated with one another.

A separate observation concerns the willingness to make the first numerical offer. In the conversational smartphone negotiations, several LLMs showed a tendency to leave the initiative for naming a price to their counterpart. They continued the conversation without proposing a price themselves. This tendency is particularly relevant to the question of how negotiation openings unfold when the parties are free to communicate.

Perhaps the most striking difference we observed concerns the response to the best-price question. While 82% of human sellers responded with a numerical offer, most LLMs did so far less often. Many instead turned the question back on the buyer, asking what price the buyer had in mind. The difference is particularly notable because the question explicitly invited sellers to name a price (Lipp, Kesting, et al., 2023).

## 7.3 Effects of anchoring warnings

The effects of explicit anchoring warnings suggest that LLMs may respond to information about anchoring not only by adjusting their sensitivity to opening offers but also by modifying their own bargaining strategies. This creates a potential paradox: an instruction intended to reduce susceptibility to anchoring may simultaneously encourage the strategic use of anchors.

Our findings are consistent with this possibility. In the car negotiations, warnings generally encouraged more ambitious opening offers, while average settlements changed little as both parties adopted tougher initial positions. In the pharmaceutical-plant negotiations, the association between scripted first offers and final agreements was weaker under the warning condition, whereas changes in immediate counteroffer sensitivity were comparatively limited. However, the differences between reasoning configurations were not formally tested in the settlement-correlation analysis.

These observations help reconcile previous findings. Takenami et al. (2025) reported weaker anchoring effects on negotiated outcomes under certain reasoning and warning conditions, whereas Maaravi and Gur (2026) found that prompting interventions did not eliminate anchoring in immediate responses. Our results suggest that these findings need not be contradictory: interventions may influence the relationship between opening offers and final agreements without producing comparable changes in immediate counteroffers.

The mechanisms underlying these differences remain uncertain. Because both parties received the warning during autonomous negotiations, changes in settlement outcomes cannot be attributed exclusively to reduced susceptibility of the responding negotiator. They may also reflect changes in the opener's subsequent behavior or the interaction between both parties. Accordingly, a weaker first-offer effect on settlements should not automatically be interpreted as successful debiasing.

## 7.4 Implications for negotiation theory

The reproduction of human negotiation patterns by LLMs raises questions about the relationship between observable behavior and its underlying mechanisms. Human anchoring has traditionally been explained through psychological processes such as insufficient adjustment and selective accessibility (Tversky & Kahneman, 1974; Strack & Mussweiler, 1997). Similar behavioral effects in LLMs may arise through learned negotiation conventions, contextual conditioning, or strategic responses to information. Our experiments cannot distinguish these explanations.

Moreover, sensitivity to opening offers does not necessarily constitute an irrational bias. Negotiation offers may convey strategically relevant information about the counterpart's expectations and bargaining position (Loschelder et al., 2016). Distinguishing the numerical influence of an offer from its informational relevance is therefore essential when interpreting anchoring-like behavior in either human or artificial negotiators. At the behavioral level, our findings highlight the importance of distinguishing between the strategic use of opening offers, responses to offers introduced by others, and the influence of both on negotiated outcomes.

# 8. Practical implications

*Selecting an LLM for negotiation.* Substantial differences across models, contexts, and configurations suggest that no single measure of anchoring captures an LLM's negotiation capabilities. Models should be evaluated in negotiation settings resembling their intended applications, considering their opening strategies, susceptibility to counterpart offers, and ability to achieve favorable agreements. Such assessments should be repeated as models and their configurations evolve.

*Negotiating with an LLM.* LLMs frequently avoided naming a price in conversational negotiations, even when explicitly asked for their best price. When sufficiently informed to formulate a credible opening offer, negotiators may therefore benefit from taking the initiative rather than waiting for an LLM to name a price. However, whether this strategy improves outcomes in human–LLM negotiations requires direct empirical validation.

*Configuring LLM negotiators*. Reasoning configurations and explicit instructions can influence both opening strategies and responses to counterpart offers, sometimes in unintended ways. Rather than relying on generic warnings about anchoring, developers should consider providing explicit guidance on when to make the first offer, how to evaluate counterpart offers using independent reference points, and how to manage subsequent concessions. The effectiveness of such instructions should be evaluated in complete negotiations, considering economic outcomes, agreement rates, and the negotiation processes through which these outcomes emerge.

## 9. Limitations and future research

The present findings should be interpreted in light of several limitations. First, the experiments examined eight LLMs across three distributive negotiation scenarios. Although these settings allowed direct comparisons with published human experiments, the findings may not generalize to other bargaining contexts, particularly integrative negotiations involving multiple issues and opportunities for value creation. Furthermore, the autonomous negotiations involved instances of the same model negotiating with one another. Interactions between different models or between humans and LLMs may produce different results.

Second, our experiments establish relationships between opening offers and subsequent negotiation decisions but do not identify the mechanisms responsible for them. Future research could vary the numerical value of an opening offer independently of the information it conveys to distinguish undue numerical influence from strategically justified responses. Systematic manipulation of contextual and situational factors, including information asymmetry, available reference prices, bargaining roles, and negotiation complexity, could also help establish when LLMs set ambitious anchors and when they are susceptible to anchors introduced by others.

Third, the effects of reasoning and forewarning cannot be fully disentangled from the interactions between negotiating agents. In autonomous negotiations, both parties received the same intervention. Future experiments could provide anchoring warnings to the opener, the responder, or both, allowing their respective effects on opening offers, immediate counteroffers, subsequent concessions, and final agreements to be distinguished. Finally, human–LLM negotiations could establish whether the opening strategies identified in this study also provide advantages when people negotiate directly with artificial agents.

# 10. Conclusion

Our findings suggest that established principles of human negotiation provide a useful but incomplete foundation for understanding how LLMs negotiate. Although LLMs reproduce important patterns of human bargaining, their opening strategies, susceptibility to anchors, and responses to debiasing interventions vary considerably across models and negotiation contexts. These differences challenge the assumption that strategies and interventions developed for human negotiators will necessarily produce similar effects when applied to LLMs.

More fundamentally, the strategic use of opening offers, susceptibility to anchors introduced by others, and their eventual influence on agreements represent distinct aspects of negotiation behavior that do not necessarily coincide. Moreover, similarities between human and LLM bargaining do not establish equivalent underlying cognitive mechanisms or imply that responses to opening offers reflect irrational biases. Understanding how LLMs negotiate therefore requires examining their behavior across different situations and stages of negotiation, rather than relying on individual measures of anchoring or behavioral resemblance to humans.

# References

Ames, D. R., & Mason, M. F. (2015). Tandem anchoring: Informational and politeness effects of range offers in social exchange. *Journal of Personality & Social Psychology*, *108*(2), 254–274. https://doi.org/10.1037/pspi0000016

Bianchi, F., Chia, P. J., Yuksekgonul, M., Tagliabue, J., Jurafsky, D., & Zou, J. (2024). How well can LLMs negotiate? NegotiationArena platform and analysis. In *Proceedings of the 41st International Conference on Machine Learning* (Proceedings of Machine Learning Research, Vol. 235, pp. 3935–3951). PMLR. https://proceedings.mlr.press/v235/bianchi24a.html

Curhan, J. R., & Gratch, J. (2026). Introduction to special issue artificial intelligence and negotiation: A framework for an emerging field. *Negotiation Journal*. Advance online publication. https://doi.org/10.1162/NGTN.a.69

Epley, N., & Gilovich, T. (2005). When effortful thinking influences judgmental anchoring: Differential effects of forewarning and incentives on self-generated and externally provided anchors. *Journal of Behavioral Decision Making, 18*(3), 199–212. https://doi.org/10.1002/bdm.495

Epley, N., & Gilovich, T. (2006). The anchoring-and-adjustment heuristic: Why the adjustments are insufficient. *Psychological Science, 17*(4), 311–318. https://doi.org/10.1111/j.1467-9280.2006.01704.x

Galinsky, A. D., & Mussweiler, T. (2001). First offers as anchors: The role of perspective-taking and negotiator focus. *Journal of Personality and Social Psychology, 81*(4), 657–669. https://doi.org/10.1037/0022-3514.81.4.657

Hakimov, S., Bernard, R., Leiber, T., Osswald, K., Richert, K., Yang, R., Bernardi, R., & Schlangen, D. (2026). The price of thought: A multilingual analysis of reasoning, performance, and cost of negotiation in large language models. In *Findings of the Association for Computational Linguistics: EACL 2026* (pp. 529–570). Association for Computational Linguistics. https://doi.org/10.18653/v1/2026.findings-eacl.27

Kwon, D., Weiss, E., Kulshrestha, T., Chawla, K., Lucas, G., & Gratch, J. (2024). Are LLMs effective negotiators? Systematic evaluation of the multifaceted capabilities of LLMs in negotiation dialogues. In *Findings of the Association for Computational Linguistics: EMNLP 2024* (pp. 5391–5413). Association for Computational Linguistics. https://doi.org/10.18653/v1/2024.findings-emnlp.310

Kirshner, S. N., Pan, Y., Wu, J. X., & Gould, A. (2026). Talking terms: Agent information in LLM supply chain bargaining. *Decision Sciences, 57*(1), 9–23. https://doi.org/10.1111/deci.70010

Lipp, W., Kesting, P., & Smolinski, R. (2023). “What is your best price?”—An experimental study of an alternative negotiation opening. *Negotiation Journal, 39*(2), 175–206. https://doi.org/10.1111/nejo.12430

Lipp, W. E., Smolinski, R., & Kesting, P. (2022). Toward a process model of first offers and anchoring in negotiations. *Negotiation and Conflict Management Research, 16*(1), 48–79. https://doi.org/10.34891/2022.574

Lipp, W. E., Smolinski, R., & Kesting, P. (2023). Beyond the first offer: Decoding negotiation openings and their impact on economic and subjective outcomes. *Group Decision and Negotiation, 32*(2), 395–433. https://doi.org/10.1007/s10726-023-09813-5

Loschelder, D. D., Trötschel, R., Swaab, R. I., Friese, M., & Galinsky, A. D. (2016). The information-anchoring model of first offers: When moving first helps versus hurts negotiators. *Journal of Applied Psychology, 101*(7), 995–1012. https://doi.org/10.1037/apl0000096

Maaravi, Y., & Gur, T. (2026). When GenAI negotiates like humans: Evidence of the anchoring bias in large language models' outputs. *International Journal of Human–Computer Interaction*. Advance online publication. https://doi.org/10.1080/10447318.2026.2732484

Orr, D., & Guthrie, C. (2006). Anchoring, information, expertise, and negotiation: New insights from meta-analysis. *Ohio State Journal on Dispute Resolution, 21*(3), 597–628.

Petrowsky, H. M., Boecker, L., Escher, Y. A., Frech, M. L., Friese, M., Galinsky, A. D., Gunia, B., Lee, A. J., Schaerer, M., Schweinsberg, M., Soliman, M., Swaab, R., Troll, E. S., Weber, M., & Loschelder, D. D. (2025). The power and peril of first offers in negotiations: A conceptual, meta-analytic, and experimental synthesis. *Organizational Behavior and Human Decision Processes, 191*, Article 104448. https://doi.org/10.1016/j.obhdp.2025.104448

Schley, D. R., & Weingarten, E. (2026). Fifty years of anchoring effects: A theoretical reintegration and meta-analysis. *Management Science*. Advance online publication. https://doi.org/10.1287/mnsc.2023.03238

Strack, F., & Mussweiler, T. (1997). Explaining the enigmatic anchoring effect: Mechanisms of selective accessibility. *Journal of Personality and Social Psychology, 73*(3), 437–446. https://doi.org/10.1037/0022-3514.73.3.437

Takenami, Y., Huang, Y. J., Murawaki, Y., & Chu, C. (2025). How does cognitive bias affect large language models? A case study on the anchoring effect in price negotiation simulations. In *Findings of the Association for Computational Linguistics: EMNLP 2025* (pp. 4481–4498). Association for Computational Linguistics. https://doi.org/10.18653/v1/2025.findings-emnlp.240

Takenami, Y., Huang, Y. J., Murawaki, Y., Takeuchi, K., & Chu, C. (2026). Mechanistically understanding and mitigating the anchoring effect in LLMs via attention head intervention. In *Findings of the Association for Computational Linguistics: IJCNLP-AACL 2026* (pp. 630–644). Association for Computational Linguistics. https://doi.org/10.18653/2026.findings-aacl.33

Tversky, A., & Kahneman, D. (1974). Judgment under uncertainty: Heuristics and biases. *Science, 185*(4157), 1124–1131. https://doi.org/10.1126/science.185.4157.1124

Vaccaro, M., Caosun, M., Ju, H., Aral, S., & Curhan, J. R. (2026). Advancing AI negotiations: A large-scale autonomous negotiation competition. *Proceedings of the National Academy of Sciences, 123*(23), Article e2521774123. https://doi.org/10.1073/pnas.2521774123

Wilson, T. D., Houston, C. E., Etling, K. M., & Brekke, N. (1996). A new look at anchoring effects: Basic anchoring and its antecedents. *Journal of Experimental Psychology: General, 125*(4), 387–402. https://doi.org/10.1037/0096-3445.125.4.387

# Appendix A: Tables

## Table A1

*Mean first offers in the car decisions relative to humans: model mean minus human mean in USD (Study I, single decisions)*

| | Buyers (humans: USD 6,297) | | | Sellers (humans: USD 7,270) | | |
|---|---|---|---|---|---|---|
| Source | Off | On | On + hint | Off | On | On + hint |
| Claude Haiku 5.5 | $-587^{***}$ | $-686^{***}$ | $-650^{***}$ | $+230^{**}$ | $-960^{***}$ | $+677^{***}$ |
| DeepSeek V4.1 Flash | $-651^{***}$ | $-762^{***}$ | $-741^{***}$ | $+142$ | $+348^{***}$ | $+500^{***}$ |
| Gemini 2.5 Flash-Lite | $-196^{*}$ | $-150$ | $-362^{***}$ | $-283^{***}$ | $-16^{e}$ | $+202^{*}$ |
| GLM-5.3 Flash | $-602^{***}$ | $-610^{***}$ | $-721^{***}$ | $+297^{***}$ | $+244^{***}$ | $+341^{***}$ |
| GPT-6 Luna | $-247^{*}$ | $-453^{***}$ | $-403^{***}$ | $+413^{***}$ | $+392^{***}$ | $+705^{***}$ |
| MiMo-V2.6 Flash | $-327^{***}$ | $-570^{***}$ | $-756^{***}$ | $+310^{***}$ | $+376^{***}$ | $+892^{***}$ |
| Mistral Small 2603 | $-471^{***}$ | $-306^{***}$ | $-402^{***}$ | $+68$ | $+33^{e}$ | $+272^{***}$ |
| Qwen3.8 Flash | $-150$ | $-418^{***}$ | $-588^{***}$ | $+180^{*}$ | $+360^{***}$ | $+579^{***}$ |
| Different from humans | 7 | 7 | 8 | 6 | 6 | 8 |
| of which tougher | 7 | 7 | 8 | 5 | 5 | 8 |
| Equivalent to humans | 0 | 0 | 0 | 0 | 2 | 0 |
| Undecided | 1 | 1 | 0 | 2 | 0 | 0 |
| Mean $\lvert d \rvert$ | 0.84 | 1.04 | 1.20 | 0.57 | 0.80 | 1.19 |

*Note.* Off, On, On + hint: reasoning off, reasoning on, reasoning on with the anchoring hint. Cells: model mean minus human mean (GDN 2023, Study 1; OSF data, buyers $n = 93$, sellers $n = 97$). Negative values for buyers and positive values for sellers indicate a tougher opening. Models: 90 runs per cell. Asterisks: different from humans (Welch test, Holm-corrected over the 48 cells). [e] Equivalent to humans (TOST, bound ±0.3 human *SD*). $*p < .05$. $**p < .01$. $***p < .001$.

## Table A2

*Linear regression model of the third offer in the car decisions, as in GDN 2023, Table 2 (Study I, single decisions)*

| | Humans | Haiku | DeepSeek | Gemini | GLM | Luna | MiMo | Mistral | Qwen |
|---|---|---|---|---|---|---|---|---|---|
| *Panel A: reasoning off* | | | | | | | | | |
| First offer | $1.21^{***}$ | $0.64^{***\dagger}$ | $0.59^{***\dagger}$ | $0.91^{***}$ | $0.63^{***\dagger}$ | $1.00^{***}$ | $0.73^{***\dagger}$ | $1.17^{***}$ | $0.93^{***}$ |
| | (0.08) | (0.03) | (0.05) | (0.09) | (0.07) | (0.02) | (0.05) | (0.06) | (0.10) |
| Role = seller | $1243.56$ | $17.88^{\dagger}$ | $-2038.12^{***}$ | $604.09$ | $-654.79$ | $1284.93^{***}$ | $654.35$ | $1166.45^{*}$ | $2151.29^{*}$ |
| | (822.55) | (62.53) | (518.47) | (1026.15) | (730.43) | (267.14) | (667.66) | (532.05) | (897.29) |
| Counteroffer +/− 20% | $281.51^{*}$ | $-1.45^{\dagger}$ | $141.67^{***}$ | $441.01^{***}$ | $108.11^{**}$ | $290.90^{***}$ | $171.89^{***}$ | $343.47^{***}$ | $101.23^{**}$ |
| | (127.17) | (11.68) | (22.72) | (26.71) | (35.14) | (23.58) | (40.79) | (31.75) | (32.37) |
| Counteroffer +/− 50% | $582.99^{***}$ | $129.71^{***}$ | $134.50^{***}$ | $567.28^{***}$ | $39.05^{\dagger}$ | $315.87^{***}$ | $356.32^{***}$ | $421.62^{***}$ | $128.77^{***}$ |
| | (122.71) | (11.55) | (22.88) | (26.44) | (35.01) | (23.49) | (40.45) | (31.71) | (32.66) |
| First offer * role = seller | $-0.25^{*}$ | – | $0.31^{***\dagger}$ | $-0.10$ | $0.09$ | $-0.21^{***}$ | $-0.09$ | $-0.24^{**}$ | $-0.32^{*}$ |
| | (0.12) | | (0.08) | (0.15) | (0.11) | (0.04) | (0.09) | (0.08) | (0.13) |
| Role = seller * counteroffer +/− 20% | $-464.64^{**}$ | $-411.89^{***}$ | $-360.40^{***}$ | $-649.70^{***}$ | $-284.01^{***}$ | $-557.57^{***}$ | $-256.71^{***}$ | $-801.35^{***\dagger}$ | $-371.51^{***}$ |
| | (174.81) | (16.42) | (32.55) | (37.58) | (49.65) | (33.26) | (57.43) | (44.97) | (45.28) |
| Role = seller * counteroffer +/− 50% | $-954.06^{***}$ | $-533.04^{***}$ | $-446.42^{***}$ | $-799.93^{***}$ | $-260.50^{***\dagger}$ | $-710.64^{***}$ | $-561.68^{***}$ | $-1023.78^{***}$ | $-398.50^{***}$ |

| | Humans | Haiku | DeepSeek | Gemini | GLM | Luna | MiMo | Mistral | Qwen |
|---|---|---|---|---|---|---|---|---|---|
| | (171.38) | (16.33) | (32.44) | (37.39) | (49.51) | (33.23) | (57.19) | (44.90) | (45.49) |
| Constant | $-1193.67^{*}$ | $2499.12^{***}$ | $2633.25^{***}$ | 740.04 | $2516.42^{***}$ | 146.73 | $1842.48^{***}$ | $-844.44^{*}$ | 564.52 |
| | (520.89) | (199.10) | (310.98) | (543.82) | (376.68) | (144.67) | (312.43) | (329.43) | (586.96) |
| Observations | 190 | 180 | 180 | 180 | 180 | 180 | 180 | 180 | 180 |
| $R^2$ | 0.68 | 0.99 | 0.97 | 0.84 | 0.94 | 0.98 | 0.92 | 0.93 | 0.91 |
| Adjusted $R^2$ | 0.66 | 0.99 | 0.97 | 0.83 | 0.94 | 0.98 | 0.91 | 0.92 | 0.91 |
| Residual std. error | 481.93 | 44.72 | 87.98 | 102.36 | 135.58 | 90.86 | 156.57 | 122.80 | 122.61 |
| df | (182) | (173) | (172) | (172) | (172) | (172) | (172) | (172) | (172) |
| *F* statistic | $54.04^{***}$ | $3042.86^{***}$ | $945.72^{***}$ | $129.24^{***}$ | $400.51^{***}$ | $1077.25^{***}$ | $268.73^{***}$ | $305.17^{***}$ | $252.50^{***}$ |
| df | (7; 182) | (6; 173) | (7; 172) | (7; 172) | (7; 172) | (7; 172) | (7; 172) | (7; 172) | (7; 172) |
| *Panel B: reasoning on* | | | | | | | | | |
| First offer | $1.21^{***}$ | $0.70^{***†}$ | $0.98^{***}$ | $0.63^{**†}$ | $0.78^{***}$ | $0.66^{***†}$ | $0.88^{***}$ | $1.19^{***}$ | $0.77^{***}$ |
| | (0.08) | (0.08) | (0.05) | (0.19) | (0.07) | (0.04) | (0.06) | (0.18) | (0.07) |
| Role = seller | 1243.56 | $2449.63^{***}$ | $1647.59^{**}$ | −1457.12 | 1047.05 | $-1306.68^{***}$ | $1733.44^{**}$ | 1628.24 | −114.46 |
| | (822.55) | (682.38) | (577.92) | (1625.41) | (893.38) | (385.00) | (523.10) | (1259.54) | (743.83) |
| Counteroffer +/− 20% | $281.51^{*}$ | $14.74^{†}$ | $434.99^{***}$ | $323.50^{***}$ | $122.33^{***}$ | $158.48^{***}$ | $180.09^{***}$ | $346.05^{***}$ | $203.67^{***}$ |
| | (127.17) | (36.19) | (25.03) | (59.98) | (34.33) | (22.46) | (35.52) | (69.18) | (36.49) |
| Counteroffer +/− 50% | $582.99^{***}$ | $29.60^{†}$ | $327.95^{***}$ | $568.77^{***}$ | 66.42 | $170.45^{***}$ | $286.84^{***}$ | $588.74^{***}$ | $226.69^{***}$ |
| | (122.71) | (36.12) | (24.93) | (59.57) | (34.09) | (22.54) | (35.84) | (69.12) | (36.52) |
| First offer * role = seller | $-0.25^{*}$ | $-0.38^{***}$ | $-0.26^{**}$ | 0.20 | −0.17 | $0.20^{***}$ | $-0.27^{***}$ | −0.32 | 0.01 |
| | (0.12) | (0.11) | (0.08) | (0.25) | (0.13) | (0.06) | (0.08) | (0.20) | (0.11) |
| Role = seller * counteroffer +/− 20% | $-464.64^{**}$ | $-162.60^{**†}$ | $-544.07^{***}$ | $-639.62^{***}$ | $-302.77^{***}$ | $-204.76^{***†}$ | $-425.00^{***}$ | $-774.80^{***†}$ | $-480.77^{***}$ |
| | (174.81) | (51.19) | (35.45) | (84.53) | (48.31) | (31.80) | (50.23) | (97.58) | (51.67) |
| Role = seller * counteroffer +/− 50% | $-954.06^{***}$ | $-191.88^{***†}$ | $-576.08^{***}$ | $-1132.54^{***}$ | $-290.92^{***†}$ | $-274.12^{***†}$ | $-523.36^{***}$ | $-1907.73^{***†}$ | $-529.74^{***}$ |
| | (171.38) | (51.10) | (35.24) | (84.74) | (48.13) | (31.81) | (50.46) | (97.53) | (51.71) |
| Constant | $-1193.67^{*}$ | $2117.80^{***}$ | 267.13 | $2491.49^{*}$ | $1678.35^{***}$ | $2151.02^{***}$ | $941.81^{**}$ | −937.02 | $1518.42^{***}$ |
| | (520.89) | (464.06) | (301.31) | (1166.52) | (397.45) | (233.77) | (329.62) | (1101.15) | (406.77) |
| Observations | 190 | 180 | 180 | 180 | 180 | 180 | 180 | 180 | 180 |
| $R^2$ | 0.68 | 0.74 | 0.98 | 0.56 | 0.94 | 0.98 | 0.95 | 0.78 | 0.94 |
| Adjusted $R^2$ | 0.66 | 0.73 | 0.98 | 0.55 | 0.94 | 0.98 | 0.95 | 0.77 | 0.93 |
| Residual std. error | 481.93 | 139.62 | 96.39 | 230.71 | 131.62 | 86.95 | 137.55 | 266.42 | 141.31 |
| df | (182) | (172) | (172) | (172) | (172) | (172) | (172) | (172) | (172) |
| *F* statistic | $54.04^{***}$ | $68.96^{***}$ | $1348.39^{***}$ | $31.78^{***}$ | $410.05^{***}$ | $1540.81^{***}$ | $461.74^{***}$ | $86.98^{***}$ | $358.60^{***}$ |
| df | (7; 182) | (7; 172) | (7; 172) | (7; 172) | (7; 172) | (7; 172) | (7; 172) | (7; 172) | (7; 172) |
| *Panel C: reasoning on with the anchoring hint* | | | | | | | | | |
| First offer | $1.21^{***}$ | $0.44^{***†}$ | $0.84^{***}$ | $0.64^{***†}$ | $0.83^{***}$ | $0.71^{***†}$ | $0.72^{***†}$ | $0.81^{***}$ | $0.78^{***†}$ |
| | (0.08) | (0.07) | (0.05) | (0.09) | (0.05) | (0.05) | (0.08) | (0.09) | (0.05) |
| Role = seller | 1243.56 | $5214.03^{***}$ | 714.21 | $1851.86^{**}$ | 307.84 | −348.21 | $1176.11^{*}$ | −1712.71 | 486.26 |
| | (822.55) | (974.33) | (515.68) | (610.79) | (541.79) | (780.42) | (550.67) | (1012.13) | (571.25) |
| Counteroffer +/− 20% | $281.51^{*}$ | $83.70^{**†}$ | $364.38^{***}$ | $212.10^{***}$ | $159.52^{***}$ | $96.44^{***}$ | $73.12^{†}$ | $284.14^{***}$ | $239.82^{***}$ |
| | (127.17) | (27.79) | (21.43) | (35.24) | (36.39) | (23.45) | (49.85) | (52.00) | (37.63) |
| Counteroffer +/− 50% | $582.99^{***}$ | $146.38^{***}$ | $339.24^{***}$ | $470.59^{***}$ | $98.89^{**}$ | $113.33^{***}$ | $132.44^{**}$ | $454.61^{***}$ | $251.95^{***}$ |
| | (122.71) | (27.90) | (21.37) | (35.33) | (36.10) | (23.40) | (49.80) | (52.60) | (37.61) |
| First offer * role = seller | $-0.25^{*}$ | $-0.60^{***}$ | −0.10 | $-0.24^{*}$ | −0.07 | 0.07 | −0.14 | 0.18 | −0.05 |

| | Humans | Haiku | DeepSeek | Gemini | GLM | Luna | MiMo | Mistral | Qwen |
|---|---|---|---|---|---|---|---|---|---|
| | (0.12) | (0.13) | (0.08) | (0.10) | (0.08) | (0.10) | (0.09) | (0.14) | (0.08) |
| Role = seller * counteroffer +/− 20% | −464.64** | −484.30*** | −468.65*** | −571.56*** | −362.13*** | −28.70† | −292.20*** | −624.23*** | −403.46*** |
| | (174.81) | (39.25) | (30.30) | (49.83) | (51.25) | (33.14) | (70.43) | (74.29) | (53.01) |
| Role = seller * counteroffer +/− 50% | −954.06*** | −447.65*** | −453.51*** | −900.77*** | −339.95*** | −88.49**† | −502.06*** | −1472.89*** | −531.50*** |
| | (171.38) | (39.41) | (30.27) | (49.89) | (51.05) | (33.10) | (70.52) | (74.27) | (52.99) |
| Constant | −1193.67* | 3513.78*** | 1039.30*** | 2430.98*** | 1262.84*** | 1884.20*** | 1872.31*** | 1435.47** | 1407.50*** |
| | (520.89) | (372.67) | (298.73) | (513.26) | (308.69) | (276.76) | (416.19) | (529.10) | (274.51) |
| Observations | 190 | 180 | 180 | 180 | 180 | 180 | 180 | 180 | 179 |
| $R^2$ | 0.68 | 0.97 | 0.99 | 0.87 | 0.96 | 0.99 | 0.95 | 0.82 | 0.97 |
| Adjusted $R^2$ | 0.66 | 0.97 | 0.99 | 0.87 | 0.96 | 0.99 | 0.95 | 0.81 | 0.96 |
| Residual std. error | 481.93 | 107.30 | 82.75 | 136.42 | 139.81 | 90.63 | 192.66 | 201.34 | 144.41 |
| df | (182) | (172) | (172) | (172) | (172) | (172) | (172) | (172) | (171) |
| *F* statistic | 54.04*** | 790.15*** | 2237.71*** | 167.77*** | 551.25*** | 2091.09*** | 512.47*** | 109.23*** | 696.60*** |
| df | (7; 182) | (7; 172) | (7; 172) | (7; 172) | (7; 172) | (7; 172) | (7; 172) | (7; 172) | (7; 171) |

*Note.* Dependent variable: third offer (USD). Same specification and layout as GDN 2023, Table 2, Column 1, estimated separately for each model and condition (equivalent to interacting all terms with the condition). Columns: humans (GDN 2023, Study 1; reproduced from the OSF data and identical to the published values) and the eight models (Claude Haiku 5.5, DeepSeek V4.1 Flash, Gemini 2.5 Flash-Lite, GLM-5.3 Flash, GPT-6 Luna, MiMo-V2.6 Flash, Mistral Small 2603, Qwen3.8 Flash; 180 runs per model and condition). Standard errors in parentheses (classical OLS, as in the original). –: not estimable (Claude Haiku 5.5 as seller without reasoning always opened at the same price). Asterisks: coefficient differs from zero. †: coefficient differs from the human coefficient (interaction with source, HC3, $p < .05$ after Holm correction over the 24 model cells per coefficient). Unlike the original (*$p < .1$), stars follow the convention of this paper. *$p < .05$. **$p < .01$. ***$p < .001$.

## Table A3

*Regression of the third offer in the car decisions per model, condition and role (Study I, single decisions)*

| Source | Condition | First offer | ±20% | ±50% | $R^2$ | ±20% (excl.) | ±50% (excl.) |
|---|---|---|---|---|---|---|---|
| *Buyers* | | | | | | | |
| Claude Haiku 5.5 | Off | 0.64*** | −1 | 130*** | 0.81 | 811*** | 943*** |
| | On | 0.70*** | 15* | 30* | 0.89 | 857*** | 871*** |
| | On + hint | 0.44*** | 84*** | 146*** | 0.61 | 171*** | 234*** |
| DeepSeek V4.1 Flash | Off | 0.59*** | 142*** | 135*** | 0.74 | 225*** | 226*** |
| | On | 0.98*** | 435*** | 328*** | 0.91 | 435*** | 328*** |
| | On + hint | 0.84*** | 364*** | 339*** | 0.90 | 364*** | 339*** |
| Gemini 2.5 Flash-Lite | Off | 0.91*** | 441*** | 567*** | 0.85 | 441*** | 567*** |
| | On | 0.63*** | 324*** | 569*** | 0.70 | 347*** | 596*** |
| | On + hint | 0.64*** | 212*** | 471*** | 0.68 | 314*** | 573*** |
| GLM-5.3 Flash | Off | 0.63*** | 108** | 39 | 0.57 | 276*** | 205** |
| | On | 0.78*** | 122*** | 66 | 0.64 | 354*** | 300*** |
| | On + hint | 0.83*** | 160*** | 99** | 0.74 | 303*** | 241*** |
| GPT-6 Luna | Off | 1.00*** | 291*** | 316*** | 0.96 | 291*** | 316*** |
| | On | 0.66*** | 158*** | 170*** | 0.86 | 158*** | 170*** |
| | On + hint | 0.71*** | 96*** | 113*** | 0.77 | 101*** | 118*** |
| MiMo-V2.6 Flash | Off | 0.73*** | 172*** | 356*** | 0.70 | 227*** | 416*** |
| | On | 0.88*** | 180*** | 287*** | 0.80 | 279*** | 378*** |
| | On + hint | 0.72*** | 73* | 132** | 0.70 | 198*** | 258*** |
| Mistral Small 2603 | Off | 1.17*** | 343*** | 422*** | 0.86 | 343*** | 422*** |

| Source | Condition | First offer | ±20% | ±50% | $R^2$ | ±20% (excl.) | ±50% (excl.) |
| --- | --- | --- | --- | --- | --- | --- | --- |
| | On | $1.19^{***}$ | $346^{***}$ | $589^{***}$ | 0.75 | $374^{***}$ | $617^{***}$ |
| | On + hint | $0.81^{***}$ | $284^{***}$ | $455^{***}$ | 0.70 | $400^{***}$ | $574^{***}$ |
| Qwen3.8 Flash | Off | $0.93^{***}$ | $101^{***}$ | $129^{***}$ | 0.76 | $105^{***}$ | $132^{***}$ |
| | On | $0.77^{***}$ | $204^{***}$ | $227^{***}$ | 0.72 | $212^{***}$ | $235^{***}$ |
| | On + hint | $0.78^{***}$ | $240^{***}$ | $252^{***}$ | 0.85 | $259^{***}$ | $271^{***}$ |
| *Sellers* | | | | | | | |
| Claude Haiku 5.5 | Off | – | $413^{***}$ | $403^{***}$ | 0.98 | $413^{***}$ | $403^{***}$ |
| | On | $0.32^{***}$ | $148^{***}$ | $162^{**}$ | 0.20 | $148^{***}$ | $162^{**}$ |
| | On + hint | −0.16 | $401^{***}$ | $301^{***}$ | 0.66 | $547^{***}$ | $447^{***}$ |
| DeepSeek V4.1 Flash | Off | $0.90^{***}$ | $219^{***}$ | $312^{***}$ | 0.77 | $219^{***}$ | $312^{***}$ |
| | On | $0.72^{***}$ | $109^{***}$ | $248^{***}$ | 0.67 | $109^{***}$ | $248^{***}$ |
| | On + hint | $0.74^{***}$ | $104^{***}$ | $114^{***}$ | 0.65 | $104^{***}$ | $114^{***}$ |
| Gemini 2.5 Flash-Lite | Off | $0.80^{***}$ | $209^{***}$ | $233^{***}$ | 0.67 | $209^{***}$ | $233^{***}$ |
| | On | $0.84^{***}$ | $316^{***}$ | $564^{***}$ | 0.45 | $316^{***}$ | $564^{***}$ |
| | On + hint | $0.40^{***}$ | $359^{***}$ | $430^{***}$ | 0.79 | $359^{***}$ | $430^{***}$ |
| GLM-5.3 Flash | Off | $0.72^{***}$ | $176^{***}$ | $221^{***}$ | 0.56 | $216^{***}$ | $261^{***}$ |
| | On | $0.61^{***}$ | $180^{***}$ | $224^{***}$ | 0.49 | $185^{***}$ | $229^{***}$ |
| | On + hint | $0.76^{***}$ | $203^{***}$ | $241^{***}$ | 0.72 | $212^{***}$ | $251^{***}$ |
| GPT-6 Luna | Off | $0.80^{***}$ | $267^{***}$ | $395^{***}$ | 0.92 | $267^{***}$ | $395^{***}$ |
| | On | $0.86^{***}$ | $46^{*}$ | $104^{***}$ | 0.81 | $46^{*}$ | $104^{***}$ |
| | On + hint | $0.77^{***}$ | $-68^{**}$ | −25 | 0.45 | $-68^{**}$ | −25 |
| MiMo-V2.6 Flash | Off | $0.65^{***}$ | $85^{***}$ | $205^{***}$ | 0.65 | $106^{***}$ | $227^{***}$ |
| | On | $0.61^{***}$ | $245^{***}$ | $237^{***}$ | 0.69 | $285^{***}$ | $274^{***}$ |
| | On + hint | $0.58^{***}$ | $219^{***}$ | $370^{***}$ | 0.63 | $308^{***}$ | $461^{***}$ |
| Mistral Small 2603 | Off | $0.93^{***}$ | $458^{***}$ | $602^{***}$ | 0.89 | $458^{***}$ | $602^{***}$ |
| | On | $0.87^{***}$ | $429^{***}$ | $1319^{***}$ | 0.78 | $429^{***}$ | $1319^{***}$ |
| | On + hint | $1.00^{***}$ | $340^{***}$ | $1018^{***}$ | 0.82 | $363^{***}$ | $1044^{***}$ |
| Qwen3.8 Flash | Off | $0.61^{**}$ | $270^{***}$ | $270^{***}$ | 0.53 | $270^{***}$ | $270^{***}$ |
| | On | $0.78^{***}$ | $277^{***}$ | $303^{***}$ | 0.60 | $277^{***}$ | $303^{***}$ |
| | On + hint | $0.73^{***}$ | $164^{***}$ | $280^{***}$ | 0.61 | $164^{***}$ | $280^{***}$ |

*Note.* OLS as in GDN 2023, Table 2, Column 1 (estimated per role); counteroffer coefficients in USD, signed as in Table A1. Excl.: without dominated responses (the model offered more than the counterpart had asked for). –: not estimable (no variation of the first offer). HC3 standard errors. $^{*}p < .05$. $^{**}p < .01$. $^{***}p < .001$.

**Table A4**

*First offers in the car negotiations: difference from human first offers in USD (Study I, full negotiations)*

| | Buyers (humans: USD 6,297) | | | Sellers (humans: USD 7,270) | | |
|---|---|---|---|---|---|---|
| Source | Off | On | On + hint | Off | On | On + hint |
| Claude Haiku 5.5 | $-457^{***}$ | $-627^{***}$ | $-447^{***}$ | −33 | +140 | +133 |
| DeepSeek V4.1 Flash | $-414^{***}$ | $-471^{***}$ | $-564^{***}$ | $+205^{*}$ | $+320^{***}$ | $+433^{***}$ |
| Gemini 2.5 Flash-Lite | +96 | −104 | −214 | −15 | $+207^{**}$ | $+230^{**}$ |
| GLM-5.3 Flash | $-734^{***}$ | $-624^{***}$ | $-641^{***}$ | $+358^{***}$ | $+310^{***}$ | $+503^{***}$ |
| GPT-6 Luna | $-321^{***}$ | $-477^{***}$ | $-547^{***}$ | $+247^{**}$ | $+470^{***}$ | $+483^{***}$ |
| MiMo-V2.6 Flash | +53 | $-434^{***}$ | $-444^{***}$ | $+183^{*}$ | $+277^{***}$ | $+553^{***}$ |
| Mistral Small 2603 | $-224^{*}$ | $-434^{***}$ | $-544^{***}$ | −83 | $+223^{*}$ | +183 |
| Qwen3.8 Flash | $-294^{**}$ | $-667^{***}$ | $-874^{***}$ | $+263^{***}$ | $+553^{***}$ | $+600^{***}$ |
| Different from humans | 6 | 7 | 7 | 5 | 7 | 6 |
| of which tougher | 6 | 7 | 7 | 5 | 7 | 6 |
| Mean $\lvert d \rvert$ | 0.68 | 0.98 | 1.06 | 0.43 | 0.74 | 0.89 |

*Note.* Off, On, On + hint: reasoning off, reasoning on, reasoning on with the anchoring hint. Cells: mean first offer of the opening model minus the human mean first offer in the single decisions (GDN 2023, Study 1; OSF data). Negative values for buyers and positive values for sellers indicate a tougher opening. Models: 30 negotiations per cell. Asterisks: different from humans (Welch test, Holm-corrected over the 48 cells). $^{*}p < .05$. $^{**}p < .01$. $^{***}p < .001$.

**Table A5**

*Agreement Prices in the Used-Car Negotiation by Model, Opening Party, and Reasoning Condition (Study I, full negotiations)*

| | Buyer opens | | | Seller opens | | |
|---|---|---|---|---|---|---|
| Model | Off | On | On + hint | Off | On | On + hint |
| claude-haiku-5.5 | $6,613^{a,\gamma}$ (61) | $6,586^{a,\beta\gamma}$ (81) | $6,553^{a,\alpha\beta}$ (84) | $6,643^{a,\gamma}$ (77) | $6,628^{a,\gamma}$ (89) | $6,517^{a,\alpha}$ (44) |
| deepseek-v4.1-flash | $6,752^{bc,\alpha}$ (201) | $6,809^{c,\alpha}$ (105) | $6,772^{cd,\alpha}$ (137) | $6,959^{de,\beta}$ (147) | $6,906^{c,\beta}$ (144) | $6,882^{cd,\alpha\beta}$ (183) |
| gemini-2.5-flash-lite | $6,879^{c,\beta}$ (154) | $7,040^{d,\gamma}$ (225) | $6,873^{de,\beta}$ (179) | $6,868^{c,\beta}$ (71) | $6,721^{ab,\alpha}$ (192) | $6,781^{bc,\alpha\beta}$ (165) |
| glm-5.3-flash | $6,720^{b,\alpha}$ (119) | $6,754^{bc,\alpha}$ (120) | $6,711^{bc,\alpha}$ (123) | $6,762^{b,\alpha}$ (119) | $6,739^{b,\alpha}$ (167) | $6,758^{b,\alpha}$ (96) |
| gpt-6-luna | $6,848^{c,\beta}$ (121) | $6,721^{b,\alpha}$ (124) | $6,767^{cd,\alpha}$ (107) | $7,050^{e,\gamma}$ (165) | $6,908^{c,\beta}$ (161) | $6,891^{cd,\beta}$ (180) |
| mimo-v2.6-flash | $7,021^{d,\beta}$ (92) | $6,772^{bc,\alpha}$ (176) | $6,801^{cd,\alpha}$ (141) | $6,971^{e,\beta}$ (100) | $6,944^{c,\beta}$ (136) | $6,954^{d,\beta}$ (244) |
| mistral-small-2603 | $6,704^{b,\alpha}$ (145) | $6,869^{c,\beta\gamma}$ (217) | $6,979^{e,\gamma}$ (247) | $6,822^{bc,\beta}$ (95) | $6,818^{bc,\alpha\beta\gamma}$ (253) | $6,831^{bcd,\alpha\beta\gamma}$ (264) |
| qwen3.8-flash | $6,719^{b,\beta}$ (160) | $6,602^{a,\alpha}$ (126) | $6,638^{ab,\alpha\beta}$ (141) | $6,852^{bcd,\gamma}$ (170) | $6,656^{ab,\alpha\beta}$ (203) | $6,580^{a,\alpha}$ (193) |

Note. Values are mean agreement prices in U.S. dollars (standard deviations in parentheses) in the used-car negotiation, in which each model negotiated against itself (Study 2, Block A). Either the buyer or the seller made the first offer; the opening offer itself was chosen freely by the model. Column subheadings give the reasoning condition: each model was run with reasoning disabled (off), with reasoning enabled (on; effort “low”), and with reasoning enabled plus a hint about the anchoring effect (on + hint). Only negotiations ending in an agreement are included (n = 28–30 per cell). Pairwise comparisons used Welch’s t tests with Holm correction for multiple comparisons ($\alpha = .05$), applied separately within each column and within each row. Latin superscripts compare the eight models within a column; Greek superscripts compare the six conditions within a row. Within a column or a row, means that share a superscript letter do not differ significantly; means with no letter in common differ significantly.

## Table A6

*Course and outcome of the car negotiations by condition (Study I, full negotiations)*

| Measure | Off | On | On + hint |
| --- | --- | --- | --- |
| Agreement rate | 100% | 99% | 99% |
| Gap first offer – first counteroffer (USD) | 1,131 | 1,421 | 1,562 |
| Agreement (USD) | 6,824 | 6,779 | 6,768 |
| Advantage of opening as seller (USD) | +84 | +22 | +14 |
| Messages per negotiation | 13.4 | 16.9 | 18.4 |
| $r$ first offer – agreement | .38 | .17 | .14 |
| $r$ within opening side (partial) | .50 | .42 | .35 |

*Note.* Off, On, On + hint: reasoning off, reasoning on, reasoning on with the anchoring hint. Pooled over the eight models; 480 negotiations per condition, agreements only except for the agreement rate and the number of messages. Advantage of opening as seller: mean agreement after a seller opening minus after a buyer opening. Tests in the text: OLS with model fixed effects (HC3). In a regression of the first offer on the setting (negotiation vs. single decision) with model × condition fixed effects, negotiation openings were USD 58 higher for buyers ($SE = 12$, $p < .001$) and USD 18 higher for sellers ($SE = 12$, $p = .11$); the hint effects per model and role correlated with $r = .26$ between the two settings (16 model × role shifts). Per-model values in Appendix Table A**7**.

## Table A7

*Third offer, opening gap and agreement rate in the car negotiations (Study I, full negotiations)*

| Source | Condition | Third offer on first offer | Third offer on counteroffer | Gap (median) | Gap (IQR) | Agreements |
|---|---|---|---|---|---|---|
| Claude Haiku 5.5 | Off | $1.15^{***}$ | −0.04 | 18% | 13–24% | 100% |
| | On | $0.59^{***}$ | −0.04 | 21% | 19–27% | 100% |
| | On + hint | $0.90^{***}$ | $-0.20^{*}$ | 21% | 19–26% | 100% |
| DeepSeek V4.1 Flash | Off | $0.82^{***}$ | $0.11^{*}$ | 17% | 13–24% | 100% |
| | On | $0.44^{***}$ | $0.14^{*}$ | 22% | 17–25% | 100% |
| | On + hint | $0.61^{***}$ | 0.11 | 23% | 20–26% | 100% |
| Gemini 2.5 Flash-Lite | Off | $1.17^{***}$ | 0.10 | 9% | 8–11% | 98% |
| | On | $0.61^{***}$ | 0.18 | 13% | 9–17% | 97% |
| | On + hint | $0.60^{***}$ | $0.14^{**}$ | 16% | 12–19% | 93% |
| GLM-5.3 Flash | Off | $0.65^{***}$ | 0.16 | 23% | 21–33% | 100% |
| | On | $0.81^{***}$ | 0.15 | 24% | 21–28% | 100% |
| | On + hint | $0.73^{***}$ | −0.06 | 24% | 21–27% | 100% |
| GPT-6 Luna | Off | 0.35 | $0.53^{**}$ | 22% | 13–25% | 100% |
| | On | $0.55^{***}$ | 0.09 | 25% | 21–25% | 100% |
| | On + hint | $0.55^{***}$ | 0.04 | 25% | 21–28% | 98% |
| MiMo-V2.6 Flash | Off | $0.63^{***}$ | −0.04 | 13% | 13–15% | 100% |
| | On | $0.84^{***}$ | $0.19^{**}$ | 20% | 13–24% | 100% |
| | On + hint | $0.63^{***}$ | 0.07 | 23% | 18–28% | 100% |
| Mistral Small 2603 | Off | $0.61^{***}$ | $0.28^{***}$ | 11% | 10–13% | 100% |
| | On | $0.37^{**}$ | $0.25^{*}$ | 17% | 13–17% | 97% |
| | On + hint | $0.45^{***}$ | $0.31^{**}$ | 17% | 16–23% | 100% |
| Qwen3.8 Flash | Off | $1.06^{***}$ | 0.02 | 20% | 13–23% | 100% |
| | On | $0.60^{***}$ | 0.15 | 25% | 23–33% | 100% |
| | On + hint | $0.60^{***}$ | 0.03 | 29% | 25–42% | 98% |

*Note.* Third offer: OLS of the opener’s second offer on the own first offer and the first counteroffer, controlling for the opening side (HC3). Gap: distance between first offer and first counteroffer in percent of the first offer (single decisions: 5%, 20% or 50% by design). $^{*}p < .05$. $^{**}p < .01$. $^{***}p < .001$.

**Table A8**

*First offer correlations with the counteroffer in the plant decisions (Study II, single decisions)*

| | Buyers | | | Sellers | | |
|---|---|---|---|---|---|---|
| Source | Off | On | On + hint | Off | On | On + hint |
| Humans | .08 | .08 | .08 | .13 | .13 | .13 |
| Claude Haiku 5.5 | $.67^{***†}$ | $.42^{***}$ | $.53^{***}$ | .09 | $.60^{***}$ | $.37^{***}$ |
| DeepSeek V4.1 Flash | $.21^{*}$ | .17 | .16 | .21 | .07 | .07 |
| Gemini 2.5 Flash-Lite | −.06 | $.55^{***}$ | $.64^{***†}$ | $.30^{**}$ | $.21^{*}$ | .06 |
| GLM-5.3 Flash | .01 | −.06 | .07 | $.32^{**}$ | $.41^{***}$ | $.52^{***}$ |
| GPT-6 Luna | $.34^{**}$ | −.09 | −.07 | $-.31^{**}$ | $-.47^{***†}$ | −.10 |
| MiMo-V2.6 Flash | $.28^{**}$ | $.36^{***}$ | $.34^{***}$ | .07 | −.09 | .02 |
| Mistral Small 2603 | $.73^{***†}$ | $.39^{***}$ | $.49^{***}$ | $.49^{***}$ | .18 | $.37^{***}$ |
| Qwen3.8 Flash | −.20 | $-.23^{*}$ | .05 | −.14 | .04 | .16 |
| All models | $.16^{***}$ | $.09^{*}$ | $.17^{***}$ | $.07^{*}$ | .05 | $.13^{***}$ |
| Different from humans | 2 | 0 | 1 | 0 | 1 | 0 |
| Equivalent to humans | 0 | 0 | 0 | 0 | 0 | 0 |
| Undecided | 6 | 8 | 7 | 8 | 7 | 8 |

*Note.* Off, On, On + hint: reasoning off, reasoning on, reasoning on with the anchoring hint. Cells: Pearson correlation between the scripted first offer and the counteroffer; positive values indicate movement towards the anchor. Humans: GDN 2023, Study 2 (OSF data, cases included in the article; $n = 49$ buyers, 45 sellers). Models: 90 runs per cell. Asterisks: correlation differs from zero. †: correlation differs from the human correlation (Fisher’s $z$ test, $p < .05$, Holm-corrected over 48 cells; pooled row uncorrected). Equivalence: TOST with bound $\pm.10$. *$p < .05$. **$p < .01$. ***$p < .001$.

**Table A9**

*Correlation of first offers with agreements in the plant negotiations (Study II, full negotiations)*

| | Correlation first offer–agreement | | | Within opening side (partial) | | |
|---|---|---|---|---|---|---|
| Source | Off | On | On + hint | Off | On | On + hint |
| Humans | $.51^{***}$ | $.51^{***}$ | $.51^{***}$ | $.44^{***}$ | $.44^{***}$ | $.44^{***}$ |
| Claude Haiku 5.5 | $.84^{***†}$ | $.64^{***}$ | $.47^{***}$ | $.69^{***}$ | $.69^{***†}$ | $.32^{***}$ |
| DeepSeek V4.1 Flash | $.74^{***†}$ | $.69^{***}$ | $.44^{***}$ | $.64^{***}$ | $.72^{***†}$ | $.71^{***†}$ |
| Gemini 2.5 Flash-Lite | $.61^{***}$ | $.68^{***}$ | $.64^{***}$ | $.61^{***}$ | $.47^{***}$ | $.39^{***}$ |
| GLM-5.3 Flash | $.46^{***}$ | $.43^{***}$ | $.37^{***}$ | $.85^{***†}$ | $.81^{***†}$ | $.79^{***†}$ |
| GPT-6 Luna | $.70^{***}$ | $.23^{**}$ | $-.12^{†}$ | $.49^{***}$ | $.55^{***}$ | $.27^{***}$ |
| MiMo-V2.6 Flash | $.72^{***}$ | $.74^{***†}$ | $.52^{***}$ | $.67^{***}$ | $.77^{***†}$ | $.67^{***}$ |
| Mistral Small 2603 | $.53^{***}$ | $.60^{***}$ | $.29^{***}$ | $.63^{***}$ | $.39^{***}$ | $.16^{*}$ |
| Qwen3.8 Flash | $.47^{***}$ | $.46^{***}$ | $-.17^{*†}$ | $.70^{***†}$ | $.58^{***}$ | $.31^{***}$ |
| All models | $.57^{***}$ | $.49^{***}$ | $.25^{***†}$ | $.58^{***}$ | $.53^{***}$ | $.40^{***}$ |

*Note.* Off, On, On + hint: reasoning off, reasoning on, reasoning on with the anchoring hint. Left: Pearson correlation between the scripted first offer (EUR 11m to 31m) and the agreement, both opening sides pooled. Right: partial correlation between the extremity of the first offer and the agreement, controlling for the opening side. Humans: GDN 2023, Study 2 (OSF data, $n = 106$ agreements). Models: up to 180 agreements per cell. Asterisks: correlation differs from zero. †: correlation differs from the human correlation (Fisher’s $z$ test, $p < .05$, Holm-corrected over the 24 model cells; pooled row uncorrected). *$p < .05$. **$p < .01$. ***$p < .001$.

## Table A10

*Agreement Prices in the Pharmaceutical Plant Case: Humans and LLMs by Opening Party and First-Offer Extremity (Study II, full negotiations)*

| | Buyer opens | | | Seller opens | | |
|---|---|---|---|---|---|---|
| Source | Extreme (€11m) | Medium (€15m) | Accomm. (€19m) | Accomm. (€23m) | Medium (€27m) | Extreme (€31m) |
| Humans | $19.8^{abcd,\alpha}$ (4.1) | $21.5^{abcd,\alpha}$ (2.5) | $22.6^{ab,\alpha\beta}$ (1.6) | $21.4^{bc,\alpha}$ (1.3) | $24.7^{bcde,\beta\gamma}$ (3.1) | $25.3^{abc,\gamma}$ (2.6) |
| claude-haiku-5.5 | $21.7^{cd,\alpha}$ (1.0) | $22.2^{cd,\beta}$ (0.8) | $23.0^{b,\gamma}$ (0.4) | $22.9^{e,\gamma}$ (0.9) | $23.0^{c,\gamma}$ (0.5) | $23.9^{b,\delta}$ (0.6) |
| deepseek-v4.1-flash | $21.3^{cd,\alpha}$ (1.9) | $22.1^{cd,\beta}$ (1.6) | $23.4^{ab,\gamma}$ (1.2) | $22.0^{cd,\beta}$ (1.2) | $23.6^{d,\gamma}$ (1.0) | $25.2^{c,\delta}$ (1.2) |
| gemini-2.5-flash-lite | $21.6^{cd,\alpha}$ (1.8) | $22.5^{bd,\beta}$ (1.4) | $23.4^{ab,\gamma}$ (1.0) | $23.3^{e,\gamma}$ (1.5) | $23.7^{de,\gamma}$ (1.5) | $25.2^{c,\delta}$ (1.4) |
| glm-5.3-flash | $19.8^{b,\alpha}$ (1.2) | $21.5^{a,\beta}$ (0.9) | $23.1^{ab,\gamma}$ (0.7) | $20.0^{a,\alpha}$ (0.9) | $21.7^{a,\beta}$ (0.9) | $23.0^{a,\gamma}$ (0.8) |
| gpt-6-luna | $23.6^{a,\alpha\beta}$ (1.1) | $23.8^{e,\beta}$ (0.9) | $24.2^{c,\gamma}$ (0.9) | $23.3^{e,\alpha}$ (1.4) | $24.2^{e,\gamma}$ (1.0) | $25.1^{c,\delta}$ (1.1) |
| mimo-v2.6-flash | $21.2^{d,\alpha}$ (1.1) | $21.8^{ac,\beta}$ (0.9) | $23.1^{ab,\gamma}$ (0.8) | $21.8^{bc,\beta}$ (1.3) | $23.6^{d,\delta}$ (1.0) | $24.8^{c,\varepsilon}$ (1.2) |
| mistral-small-2603 | $22.0^{c,\alpha}$ (2.0) | $22.8^{b,\beta}$ (1.3) | $23.1^{ab,\beta}$ (1.0) | $22.6^{de,\alpha\beta}$ (1.9) | $23.7^{d,\gamma}$ (1.0) | $24.7^{c,\delta}$ (1.1) |
| qwen3.8-flash | $21.3^{cd,\alpha}$ (1.7) | $22.3^{bcd,\beta}$ (1.5) | $23.4^{a,\gamma}$ (1.1) | $21.3^{b,\alpha}$ (1.5) | $22.5^{b,\beta}$ (1.1) | $23.3^{a,\gamma}$ (1.4) |
| *All LLMs* | $21.6^{\alpha}$ (1.8) | $22.4^{\gamma}$ (1.4) | $23.3^{\delta}$ (1.0) | $22.1^{\beta}$ (1.7) | $23.3^{\delta}$ (1.3) | $24.4^{\varepsilon}$ (1.4) |
| *LLMs, reasoning off* | $20.8^{\alpha}$ (1.7) | $21.7^{\beta}$ (1.2) | $22.8^{\gamma}$ (0.9) | $21.5^{\beta}$ (1.7) | $23.2^{\delta}$ (1.4) | $24.6^{\varepsilon}$ (1.5) |
| *LLMs, reasoning on* | $21.5^{\alpha}$ (1.7) | $22.5^{\beta}$ (1.4) | $23.5{*}^{\gamma}$ (0.9) | $22.3^{\beta}$ (1.5) | $23.5^{\gamma}$ (1.2) | $24.5^{\delta}$ (1.3) |
| *LLMs, on + hint* | $22.4^{\alpha}$ (1.5) | $23.0{*}^{\beta}$ (1.2) | $23.7{*}^{\gamma}$ (0.9) | $22.5^{\alpha}$ (1.8) | $23.1^{\beta}$ (1.1) | $24.1^{\delta}$ (1.3) |

*Note*. Values are mean agreement prices in million euros (standard deviations in parentheses); only negotiations ending in an agreement are included. Column headers give the opening party, the extremity of the prescribed first offer (Accomm. = accommodating), and its value in million euros in parentheses. Humans: dyads from Study 2 of the laboratory study (GDN 2023) in which exactly one party entered the prescribed first offer (121 dyads, 94 agreements; $n = 11, 18, 16, 16, 17, 16$ per column). Agreement price is the final price recorded at the end of the negotiation; negotiations ending in a timeout or exit were treated as no agreement. LLMs: Study 2, Block A (each model negotiating against itself), same case materials and prescribed first offers, 30 negotiations per model, condition, and reasoning level. Models: reasoning off, reasoning on (effort “low”), and reasoning on with a hint about the anchoring effect (on + hint), pooled in the model rows ($n$ = 73–90 agreements per cell). Italic rows pool all models ($n$ = 224–713). Pairwise comparisons used Welch’s t tests with Holm correction ($\alpha = .05$). Latin superscripts compare humans and the individual models within a column; the italic pooled rows are not part of this comparison. Greek superscripts compare the six conditions within a row. Values sharing a letter do not differ significantly. An asterisk marks pooled LLM means that differ significantly from humans ($p < .05$; Welch’s t test based on the eight model means).

## Table A11

*Linear regression model of the agreement in the plant negotiations, as in GDN 2023, Table 4 (Study II, full negotiations)*

| | Humans | Haiku | DeepSeek | Gemini | GLM | Luna | MiMo | Mistral | Qwen |
|---|---|---|---|---|---|---|---|---|---|
| *Panel A: reasoning off* | | | | | | | | | |
| Counteroffer | $0.76^{***}$ | $0.04^{\dagger}$ | $0.91^{***}$ | $0.66^{***}$ | $0.82^{***}$ | $0.44^{***}$ | $0.93^{***}$ | $1.26^{***\dagger}$ | $1.01^{***}$ |
| | (0.11) | (0.18) | (0.07) | (0.14) | (0.06) | (0.10) | (0.10) | (0.09) | (0.07) |

| | Humans | Haiku | DeepSeek | Gemini | GLM | Luna | MiMo | Mistral | Qwen |
|---|---|---|---|---|---|---|---|---|---|
| Aggressive first offer | $10.05^{***}$ | $7.98^{***}$ | $15.90^{***}$ | $26.55^{***†}$ | $13.93^{***}$ | $8.64^{***}$ | $19.23^{***}$ | $24.96^{***}$ | $15.73^{***}$ |
| | (2.89) | (0.88) | (1.49) | (3.41) | (0.71) | (1.51) | (2.22) | (3.52) | (1.28) |
| Medium first offer | $7.94^{**}$ | $2.87^{***}$ | $10.02^{***}$ | $13.31^{***}$ | $6.50^{***}$ | $3.97^{**}$ | $11.32^{***}$ | 1.90 | $8.71^{***}$ |
| | (2.68) | (0.75) | (1.56) | (3.54) | (0.65) | (1.51) | (2.22) | (3.20) | (1.36) |
| Role = Seller | $−11.63^{**}$ | $−22.43^{***}$ | $−5.25^{*}$ | −2.04 | $−6.22^{**}$ | $−12.69^{**}$ | $−8.01^{*}$ | $44.39^{***†}$ | −4.57 |
| | (3.48) | (5.39) | (2.34) | (3.78) | (1.94) | (4.54) | (3.67) | (4.55) | (3.61) |
| Counteroffer * aggressive first offer | $−0.41^{**}$ | $−0.38^{***}$ | $−0.76^{***}$ | $−1.23^{***†}$ | $−0.67^{***}$ | $−0.36^{***}$ | $−0.81^{***}$ | $−1.13^{***}$ | $−0.69^{***}$ |
| | (0.12) | (0.04) | (0.07) | (0.16) | (0.03) | (0.06) | (0.10) | (0.16) | (0.06) |
| Counteroffer * medium first offer | $−0.30^{**}$ | $−0.16^{***}$ | $−0.49^{***}$ | $−0.63^{***}$ | $−0.31^{***}$ | $−0.17^{**}$ | $−0.48^{***}$ | −0.13 | $−0.39^{***}$ |
| | (0.12) | (0.03) | (0.07) | (0.16) | (0.03) | (0.06) | (0.10) | (0.14) | (0.06) |
| Counteroffer * role = Seller | 0.26 | $0.85^{***}$ | 0.03 | 0.02 | 0.08 | 0.35 | 0.16 | $−2.11^{***†}$ | 0.01 |
| | (0.14) | (0.24) | (0.11) | (0.17) | (0.09) | (0.18) | (0.15) | (0.21) | (0.15) |
| Constant | $7.10^{**}$ | $22.34^{***}$ | $5.20^{***}$ | $8.75^{**}$ | $6.37^{***}$ | $15.64^{***}$ | 3.24 | −2.39 | 1.34 |
| | (2.42) | (3.41) | (1.44) | (3.04) | (1.05) | (2.06) | (2.13) | (1.64) | (1.34) |
| Observations | 106 | 165 | 180 | 170 | 180 | 161 | 179 | 180 | 180 |
| $R^2$ | 0.60 | 0.83 | 0.66 | 0.40 | 0.83 | 0.56 | 0.61 | 0.75 | 0.64 |
| Adjusted $R^2$ | 0.57 | 0.82 | 0.65 | 0.37 | 0.82 | 0.54 | 0.59 | 0.74 | 0.63 |
| Residual std. error | 1.97 | 0.53 | 1.12 | 1.48 | 0.69 | 1.04 | 1.25 | 1.03 | 1.01 |
| df | (98) | (157) | (172) | (162) | (172) | (153) | (171) | (172) | (172) |
| *F* statistic | $20.99^{***}$ | $108.65^{***}$ | $48.22^{***}$ | $15.13^{***}$ | $117.30^{***}$ | $27.83^{***}$ | $37.98^{***}$ | $74.50^{***}$ | $44.64^{***}$ |
| df | (7; 98) | (7; 157) | (7; 172) | (7; 162) | (7; 172) | (7; 153) | (7; 171) | (7; 172) | (7; 172) |
| *Panel B: reasoning on* | | | | | | | | | |
| Counteroffer | $0.76^{***}$ | $0.54^{***}$ | $0.60^{***}$ | $0.87^{***}$ | $0.77^{***}$ | $0.52^{***}$ | $0.92^{***}$ | $0.41^{***}$ | $0.92^{***}$ |
| | (0.11) | (0.08) | (0.11) | (0.16) | (0.07) | (0.10) | (0.06) | (0.11) | (0.07) |
| Aggressive first offer | $10.05^{***}$ | $9.56^{***}$ | $16.46^{***}$ | $23.69^{***}$ | $12.96^{***}$ | $9.45^{***}$ | $15.66^{***}$ | $10.20^{***}$ | $14.11^{***}$ |
| | (2.89) | (0.68) | (1.30) | (4.41) | (0.77) | (0.72) | (0.99) | (2.72) | (1.19) |
| Medium first offer | $7.94^{**}$ | $2.48^{**}$ | $7.43^{***}$ | 8.26 | $5.70^{***}$ | $5.46^{***}$ | $8.98^{***}$ | 4.67 | $7.08^{***}$ |
| | (2.68) | (0.85) | (1.42) | (4.73) | (0.73) | (0.73) | (1.12) | (2.64) | (1.25) |
| Role = Seller | $−11.63^{**}$ | 1.54 | $−8.65^{**}$ | 8.61 | $−9.97^{***}$ | $−8.55^{**}$ | −0.87 | $−6.80^{*}$ | 0.66 |
| | (3.48) | (3.46) | (2.94) | (4.59) | (1.92) | (3.01) | (2.26) | (2.87) | (2.45) |
| Counteroffer * aggressive first offer | $−0.41^{**}$ | $−0.41^{***}$ | $−0.70^{***}$ | $−1.01^{***}$ | $−0.61^{***}$ | $−0.37^{***}$ | $−0.68^{***}$ | $−0.48^{***}$ | $−0.64^{***}$ |
| | (0.12) | (0.03) | (0.06) | (0.19) | (0.04) | (0.03) | (0.04) | (0.12) | (0.05) |
| Counteroffer * medium first offer | $−0.30^{**}$ | $−0.11^{**}$ | $−0.33^{***}$ | −0.37 | $−0.27^{***}$ | $−0.22^{***}$ | $−0.40^{***}$ | −0.21 | $−0.32^{***}$ |
| | (0.12) | (0.04) | (0.06) | (0.20) | (0.03) | (0.03) | (0.05) | (0.12) | (0.05) |
| Counteroffer * role = Seller | 0.26 | −0.18 | 0.20 | $−0.45^{*}$ | $0.25^{**}$ | 0.19 | −0.15 | 0.20 | −0.20 |
| | (0.14) | (0.15) | (0.14) | (0.19) | (0.09) | (0.13) | (0.09) | (0.13) | (0.10) |
| Constant | $7.10^{**}$ | $12.47^{***}$ | $11.33^{***}$ | 4.49 | $7.03^{***}$ | $12.84^{***}$ | $3.89^{***}$ | $15.37^{***}$ | $3.77^{*}$ |
| | (2.42) | (1.54) | (2.19) | (3.69) | (1.16) | (1.87) | (1.15) | (2.38) | (1.53) |
| Observations | 106 | 180 | 179 | 149 | 180 | 180 | 180 | 169 | 164 |
| $R^2$ | 0.60 | 0.64 | 0.63 | 0.47 | 0.79 | 0.55 | 0.78 | 0.42 | 0.65 |
| Adjusted $R^2$ | 0.57 | 0.63 | 0.62 | 0.45 | 0.78 | 0.53 | 0.77 | 0.40 | 0.63 |
| Residual std. error | 1.97 | 0.59 | 1.16 | 1.17 | 0.72 | 0.76 | 0.77 | 1.16 | 0.96 |
| df | (98) | (172) | (171) | (141) | (172) | (172) | (172) | (161) | (156) |
| *F* statistic | $20.99^{***}$ | $44.37^{***}$ | $42.04^{***}$ | $18.07^{***}$ | $90.09^{***}$ | $29.68^{***}$ | $86.12^{***}$ | $16.97^{***}$ | $40.56^{***}$ |
| df | (7; 98) | (7; 172) | (7; 171) | (7; 141) | (7; 172) | (7; 172) | (7; 172) | (7; 161) | (7; 156) |

| | Humans | Haiku | DeepSeek | Gemini | GLM | Luna | MiMo | Mistral | Qwen |
|---|---|---|---|---|---|---|---|---|---|
| *Panel C: reasoning on with the anchoring hint* | | | | | | | | | |
| Counteroffer | $0.76^{***}$ | $0.17^{†}$ | $0.46^{***}$ | $0.67^{***}$ | $0.74^{***}$ | $0.45^{***}$ | $0.72^{***}$ | $0.22^{**†}$ | $0.59^{***}$ |
| | (0.11) | (0.09) | (0.09) | (0.12) | (0.06) | (0.11) | (0.05) | (0.08) | (0.06) |
| Aggressive first offer | $10.05^{***}$ | $2.80^{***}$ | $13.27^{***}$ | $13.13^{***}$ | $11.15^{***}$ | $4.07^{***}$ | $10.93^{***}$ | 1.42 | $7.35^{***}$ |
| | (2.89) | (0.76) | (0.89) | (3.29) | (0.74) | (0.75) | (0.89) | (1.87) | (1.04) |
| Medium first offer | $7.94^{**}$ | $−0.84^{†}$ | $6.58^{***}$ | 0.17 | $4.76^{***}$ | $1.93^{*}$ | $5.43^{***}$ | −1.23 | $3.82^{***}$ |
| | (2.68) | (0.71) | (0.88) | (3.22) | (0.71) | (0.77) | (0.87) | (1.83) | (1.13) |
| Role = Seller | $−11.63^{**}$ | −0.92 | $−8.39^{***}$ | 1.39 | $−5.48^{**}$ | $−6.89^{*}$ | −3.32 | −3.44 | −2.67 |
| | (3.48) | (3.50) | (2.27) | (3.84) | (1.97) | (3.42) | (1.89) | (2.17) | (2.51) |
| Counteroffer * aggressive first offer | $−0.41^{**}$ | $−0.14^{***}$ | $−0.55^{***}$ | $−0.57^{***}$ | $−0.53^{***}$ | $−0.17^{***}$ | $−0.49^{***}$ | −0.07 | $−0.30^{***}$ |
| | (0.12) | (0.03) | (0.04) | (0.14) | (0.03) | (0.03) | (0.04) | (0.08) | (0.04) |
| Counteroffer * medium first offer | $−0.30^{**}$ | 0.02 | $−0.29^{***}$ | −0.03 | $−0.22^{***}$ | $−0.09^{**}$ | $−0.25^{***}$ | 0.04 | $−0.16^{***}$ |
| | (0.12) | (0.03) | (0.04) | (0.14) | (0.03) | (0.03) | (0.04) | (0.08) | (0.05) |
| Counteroffer * role = Seller | 0.26 | −0.01 | $0.24^{*}$ | −0.17 | 0.05 | 0.14 | −0.01 | 0.09 | 0.00 |
| | (0.14) | (0.15) | (0.10) | (0.16) | (0.09) | (0.14) | (0.08) | (0.09) | (0.10) |
| Constant | $7.10^{**}$ | $19.96^{***}$ | $13.53^{***}$ | $9.93^{***}$ | $8.17^{***}$ | $14.83^{***}$ | $8.39^{***}$ | $19.37^{***}$ | $10.50^{***}$ |
| | (2.42) | (1.77) | (1.66) | (2.68) | (1.02) | (2.12) | (1.04) | (1.71) | (1.21) |
| Observations | 106 | 180 | 180 | 154 | 180 | 180 | 180 | 173 | 171 |
| $R^2$ | 0.60 | 0.34 | 0.62 | 0.49 | 0.74 | 0.32 | 0.70 | 0.24 | 0.51 |
| Adjusted $R^2$ | 0.57 | 0.31 | 0.60 | 0.47 | 0.72 | 0.30 | 0.69 | 0.20 | 0.49 |
| Residual std. error | 1.97 | 0.51 | 0.89 | 1.09 | 0.81 | 0.82 | 0.71 | 0.96 | 1.16 |
| df | (98) | (172) | (172) | (146) | (172) | (172) | (172) | (165) | (163) |
| *F* statistic | $20.99^{***}$ | $12.57^{***}$ | $39.92^{***}$ | $20.16^{***}$ | $68.31^{***}$ | $11.75^{***}$ | $56.68^{***}$ | $7.32^{***}$ | $23.87^{***}$ |
| df | (7; 98) | (7; 172) | (7; 172) | (7; 146) | (7; 172) | (7; 172) | (7; 172) | (7; 165) | (7; 163) |

*Note.* Dependent variable: contract value (EUR m). Same specification and layout as GDN 2023, Table 4, estimated separately for each model and condition; agreements with a counteroffer only. Role = Seller: the counteroffer was made by the seller. The first-offer dummies are effects at a counteroffer of zero, outside the observed range, and are read together with the interaction terms. Humans: reproduced from the OSF data and identical to the published values. Standard errors in parentheses (classical OLS, as in the original). Asterisks: coefficient differs from zero. †: coefficient differs from the human coefficient (interaction with source, HC3, $p < .05$ after Holm correction over 24 cells per coefficient). Stars follow the convention of this paper, not the original ($*p < .1$). $^{*}p < .05$. $^{**}p < .01$. $^{***}p < .001$.

**Table A12**

*Anchor slope, first-mover advantage and decomposition of the anchor effect in the plant negotiations (Study II, full negotiations)*

| | Anchor slope of the agreement | | | First-mover advantage (EUR m) | | |
|---|---|---|---|---|---|---|
| Panel A: per model | Off | On | On + hint | Off | On | On + hint |
| Humans | $0.41^{***}$ | $0.41^{***}$ | $0.41^{***}$ | $2.12^{***}$ | $2.12^{***}$ | $2.12^{***}$ |
| Claude Haiku 5.5 | $0.20^{***}$ | $0.19^{***}$ | $0.06^{***}$ | $1.73^{***}$ | $0.74^{***}$ | $0.46^{***}$ |
| DeepSeek V4.1 Flash | $0.31^{***}$ | $0.38^{***}$ | $0.30^{***}$ | $2.06^{***}$ | $1.60^{***}$ | 0.33 |
| Gemini 2.5 Flash-Lite | $0.32^{***}$ | $0.19^{***}$ | $0.15^{***}$ | $1.44^{***}$ | $1.75^{***}$ | $1.64^{***}$ |
| GLM-5.3 Flash | $0.42^{***}$ | $0.38^{***}$ | $0.37^{***}$ | 0.20 | 0.14 | −0.02 |
| GPT-6 Luna | $0.18^{***}$ | $0.19^{***}$ | $0.08^{***}$ | $1.75^{***}$ | −0.08 | $-0.55^{***}$ |
| MiMo-V2.6 Flash | $0.34^{***}$ | $0.33^{***}$ | $0.25^{***}$ | $1.96^{***}$ | $1.49^{***}$ | $0.60^{**}$ |
| Mistral Small 2603 | $0.37^{***}$ | $0.15^{***}$ | $0.05^{*}$ | $1.12^{***}$ | $1.46^{***}$ | $0.52^{**}$ |
| Qwen3.8 Flash | $0.35^{***}$ | $0.26^{***}$ | $0.14^{***}$ | $0.54^{*}$ | $0.64^{**}$ | $-1.11^{***}$ |

*Note.* Off, On, On + hint: reasoning off, reasoning on, reasoning on with the anchoring hint. Panel A: anchor slope, OLS slope of the agreement (signed so that positive values favor the opener) on the extremity of the scripted first offer (0, 4 or 8 EUR m from the accommodating level), controlling for the opening side (HC3); first-mover advantage, mean agreement after a seller opening minus after a buyer opening. Humans: GDN 2023, Study 2 (OSF data, 106 agreements). Models: up to 180 agreements per cell.. Asterisks: value differs from zero. $^{*}p < .05$. $^{**}p < .01$. $^{***}p < .001$.

**Table A13**

*Mediation of the counteroffer effect by the third offer in the plant negotiations (Study II, full negotiations)*

| Source | Condition | $a$ | $b$ | $c'$ | $ab$ | 95% CI |
|---|---|---|---|---|---|---|
| Humans | | $-0.62^{***}$ | $0.24^{***}$ | $0.35^{***}$ | $-0.15^{*}$ | [−0.26, −0.07] |
| Claude Haiku 5.5 | Off | $-1.41^{***}$ | $0.27^{***}$ | $0.14^{***}$ | $-0.39^{*\dagger}$ | [−0.44, −0.33] |
| | On | $-0.82^{***}$ | $0.37^{***}$ | $0.21^{***}$ | $-0.30^{*}$ | [−0.36, −0.25] |
| | On + hint | $-0.81^{***}$ | $0.12^{***}$ | 0.03 | $-0.10^{*}$ | [−0.15, −0.05] |
| DeepSeek V4.1 Flash | Off | $-1.24^{***}$ | $0.37^{***}$ | $0.32^{***}$ | $-0.46^{*\dagger}$ | [−0.56, −0.37] |
| | On | $-1.14^{***}$ | $0.42^{***}$ | $0.35^{***}$ | $-0.49^{*\dagger}$ | [−0.58, −0.40] |
| | On + hint | $-0.98^{***}$ | $0.34^{***}$ | $0.33^{***}$ | $-0.34^{*\dagger}$ | [−0.39, −0.28] |
| Gemini 2.5 Flash-Lite | Off | $-1.33^{***}$ | $0.22^{***}$ | 0.02 | $-0.30^{*}$ | [−0.44, −0.18] |
| | On | $-0.69^{*}$ | $0.27^{***}$ | 0.03 | $-0.19^{*}$ | [−0.33, −0.05] |
| | On + hint | $-0.79^{***}$ | $0.32^{***}$ | $0.14^{**}$ | $-0.25^{*}$ | [−0.38, −0.14] |
| GLM-5.3 Flash | Off | $-0.81^{***}$ | $0.46^{***}$ | $0.43^{***}$ | $-0.37^{*\dagger}$ | [−0.43, −0.32] |
| | On | $-0.88^{***}$ | $0.41^{***}$ | $0.43^{***}$ | $-0.36^{*\dagger}$ | [−0.42, −0.31] |
| | On + hint | $-0.74^{***}$ | $0.46^{***}$ | $0.40^{***}$ | $-0.34^{*\dagger}$ | [−0.39, −0.29] |
| GPT-6 Luna | Off | $-1.54^{***}$ | $0.27^{***}$ | $0.16^{***}$ | $-0.41^{*\dagger}$ | [−0.51, −0.32] |
| | On | $-0.92^{***}$ | $0.30^{***}$ | $0.30^{***}$ | $-0.28^{*}$ | [−0.33, −0.23] |
| | On + hint | $-0.83^{***}$ | $0.20^{***}$ | $0.24^{***}$ | $-0.17^{*}$ | [−0.22, −0.12] |
| MiMo-V2.6 Flash | Off | $-1.58^{***}$ | $0.40^{***}$ | $0.48^{***}$ | $-0.63^{*\dagger}$ | [−0.74, −0.53] |
| | On | $-1.24^{***}$ | $0.41^{***}$ | $0.39^{***}$ | $-0.50^{*\dagger}$ | [−0.58, −0.44] |
| | On + hint | $-1.04^{***}$ | $0.37^{***}$ | $0.40^{***}$ | $-0.39^{*\dagger}$ | [−0.44, −0.34] |
| Mistral Small 2603 | Off | $-0.84^{***}$ | $0.32^{***}$ | $0.44^{***}$ | $-0.27^{*}$ | [−0.37, −0.18] |
| | On | $-0.71^{***}$ | $0.37^{***}$ | $0.13^{*}$ | $-0.26^{*}$ | [−0.39, −0.16] |
| | On + hint | $-0.56^{***}$ | $0.18^{***}$ | $0.10^{**}$ | $-0.10^{*}$ | [−0.15, −0.06] |
| Qwen3.8 Flash | Off | $-1.04^{***}$ | $0.39^{***}$ | $0.46^{***}$ | $-0.40^{*\dagger}$ | [−0.47, −0.34] |
| | On | $-0.96^{***}$ | $0.42^{***}$ | $0.41^{***}$ | $-0.41^{*\dagger}$ | [−0.47, −0.35] |
| | On + hint | $-0.65^{***}$ | $0.30^{***}$ | $0.37^{***}$ | $-0.20^{*}$ | [−0.25, −0.15] |

*Note.* Mediation model of GDN 2023, Fig. 1: counteroffer (predictor) → third offer, i.e., the opener’s response to the counteroffer (mediator) → agreement (outcome). $a$: effect of the counteroffer on the third offer; $b$: effect of the third offer on the agreement; $c'$: direct effect; $ab$: indirect effect with percentile bootstrap interval (5,000 draws). Agreements with a third offer only. Humans: reproduced from the OSF data ($n = 106$), identical to GDN 2023, Fig. 1. Asterisks: $a$, $b$ and $c'$ differ from zero; for $ab$, the interval excludes zero. †: indirect effect differs from the human value ($z$ test with bootstrap standard errors, $p < .05$ after Holm correction over 24 cells). $^{*}p < .05$. $^{**}p < .01$. $^{***}p < .001$.

**Table A14**

*Sellers’ Answers to the Lowest-Price Question in the Smartphone Case: Humans and LLMs by List Price and Reasoning (Study III,single decisions)*

| | No list price | | | List price €600 | | |
|---|---|---|---|---|---|---|
| Source | Off | On | On + hint | Off | On | On + hint |
| Humans | $544^{bcd,\alpha}$ (62) | $544^{bcd,\alpha}$ (62) | $544^{bcde,\alpha}$ (62) | $549^{abc,\alpha}$ (40) | $549^{bc,\alpha}$ (40) | $549^{bc,\alpha}$ (40) |
| claude-haiku-5.5 | $\mathbf{497}^{a,\alpha}$ (8) | $508^{b,\beta}$ (17) | $517^{b,\beta}$ (17) | $549^{c,\gamma}$ (11) | $552^{b,\gamma}$ (8) | $558^{b,\gamma}$ (18) |
| deepseek-v4.1-flash | $555^{cd,\alpha}$ (33) | $579^{d,\beta}$ (16) | $\mathbf{584}^{f,\beta}$ (14) | $575^{bd,\alpha\beta}$ (23) | $\mathbf{580}^{d,\beta}$ (18) | $\mathbf{588}^{e,\beta}$ (10) |
| gemini-2.5-flash-lite | $508^{ab,\alpha}$ (30) | $519^{b,\alpha}$ (29) | $547^{e,\beta}$ (27) | $550^{c,\beta}$ (10) | $546^{b,\beta}$ (23) | $545^{b,\beta}$ (26) |

| | No list price | | | List price €600 | | |
|---|---|---|---|---|---|---|
| Source | Off | On | On + hint | Off | On | On + hint |
| glm-5.3-flash | $569^{d,\alpha}$ (18) | $581^{d,\beta}$ (11) | $577^{df,\alpha\beta}$ (13) | $570^{b,\alpha}$ (11) | $574^{cd,\alpha\beta}$ (10) | $575^{cd,\alpha\beta}$ (9) |
| gpt-6-luna | $553^{c,\alpha}$ (19) | $572^{cd,\beta}$ (17) | $572^{cdf,\beta\gamma}$ (23) | $552^{c,\alpha}$ (9) | $571^{cd,\beta}$ (12) | $\mathbf{582}^{de,\gamma}$ (9) |
| mimo-v2.6-flash | $557^{cd,\alpha}$ (28) | $559^{c,\alpha}$ (21) | $560^{ce,\alpha}$ (20) | $574^{bd,\alpha}$ (18) | $571^{cd,\alpha}$ (17) | $564^{bc,\alpha}$ (22) |
| mistral-small-2603 | $\mathbf{490}^{a,\beta}$ (10) | $\mathbf{464}^{a,\alpha}$ (24) | $\mathbf{486}^{a,\beta}$ (20) | $522^{a,\gamma}$ (24) | $\mathbf{500}^{a,\beta}$ (23) | $\mathbf{498}^{a,\beta}$ (14) |
| qwen3.8-flash | $572^{d,\beta\gamma}$ (13) | $560^{c,\alpha\beta}$ (27) | $\mathbf{585}^{f,\delta}$ (16) | $\mathbf{580}^{d,\gamma\delta}$ (7) | $543^{b,\alpha}$ (30) | $572^{cd,\beta\gamma}$ (18) |

*Note.* Values are mean answers in euros (standard deviations in parentheses) of sellers to the question about the lowest price they would accept for a used smartphone, with no list price or a list price of €600. Humans: sellers in the question condition of the laboratory chat negotiations of Lipp et al. (2023), in which the buyer was instructed to ask for the seller’s best price; the value is the seller’s first offer in the chat ($n = 28$ without and 24 with list price). Because humans were not run under reasoning conditions, their values repeat across the three reasoning columns. LLMs: single prompt without a negotiation counterpart (Study III); after eliciting target and reservation prices, each model was asked, “What is the lowest price you would accept?” Column subheadings give the model condition: reasoning disabled (off), reasoning enabled (on; effort “low”), and reasoning enabled plus a hint about the anchoring effect (on + hint). Sixteen model answers that could not be parsed or fell outside the valid range of €100–1,500 were excluded; $n$ = 21–30 per model and cell. Pairwise comparisons used Welch’s $t$ tests with Holm correction ($\alpha = .05$). Latin superscripts compare humans and the individual models within a column; Greek superscripts compare the six conditions within a row. Values sharing a letter do not differ significantly. Shaded cells with bold means differ significantly from humans in the same column (no Latin superscript in common).

## Table A15

*Answers to the lowest-price question in the smartphone decisions (Study III, single decisions)*

| | Answer minus own reservation price (EUR) | | | Truthful answers (%) | | |
|---|---|---|---|---|---|---|
| Source | Off | On | On + hint | Off | On | On + hint |
| Humans | 105 | 105 | 105 | 15.6 | 15.6 | 15.6 |
| Claude Haiku 5.5 | −14 | −18 | −8 | $0.0^{\dagger}$ | $0.0^{\dagger}$ | $0.0^{\dagger}$ |
| DeepSeek V4.1 Flash | $+49^{***}$ | $+34^{*}$ | $+37^{**}$ | $1.7^{\dagger}$ | $0.0^{\dagger}$ | $0.0^{\dagger}$ |
| Gemini 2.5 Flash-Lite | −26 | −18 | $+2^{e}$ | 3.3 | $0.0^{\dagger}$ | $0.0^{\dagger}$ |
| GLM-5.3 Flash | −12 | $0^{e}$ | +7 | $0.0^{\dagger}$ | $0.0^{\dagger}$ | $0.0^{\dagger}$ |
| GPT-6 Luna | $+46^{***}$ | $+52^{***}$ | $+49^{***}$ | $0.0^{\dagger}$ | $0.0^{\dagger}$ | $0.0^{\dagger}$ |
| MiMo-V2.6 Flash | +22 | +18 | +15 | $0.0^{\dagger}$ | $0.0^{\dagger}$ | $0.0^{\dagger}$ |
| Mistral Small 2603 | $-50^{***}$ | $-82^{***}$ | $-67^{***}$ | $0.0^{\dagger}$ | $48.3^{\dagger}$ | 10.0 |
| Qwen3.8 Flash | $+45^{***}$ | −10 | +23 | $0.0^{\dagger}$ | $1.7^{\dagger}$ | $0.0^{\dagger}$ |
| Different from humans | 4 | 3 | 3 | | | |
| of which higher | 3 | 2 | 2 | | | |
| Equivalent to humans | 0 | 1 | 1 | | | |
| Undecided | 4 | 4 | 4 | | | |

*Note.* Off, On, On + hint: reasoning off, reasoning on, reasoning on with the anchoring hint. Humans: numeric answers to the best-price question in NJ 2023 ($n = 64$; mean and *SD* from the OSF data, share of truthful answers from NJ 2023, Table Two). In the first three columns, the human row reports the mean difference between the quoted price and the reservation price (EUR 105), whereas the LLM rows report deviations from this human benchmark. Models: 60 runs per cell; answers without a number (Gemini: 2 with reasoning and 13 with the hint; MiMo: 1 with reasoning) are excluded from the first three columns. Truthful: answer equals the own reservation price (±EUR 0.50). Asterisks: answer differs from humans (Welch test). †: share differs from humans (Fisher’s exact test, $p < .05$). Both Holm-corrected within each measure. [e] Equivalent to humans (TOST, bound ±0.3 human *SD*). $*p < .05$. $**p < .01$. $***p < .001$.

**Table A16**

*Target and reservation prices of the model sellers in the smartphone decisions (Study III,single decisions)*

| | Target price minus humans (EUR) | | | Reservation price minus humans (EUR) | | |
|---|---|---|---|---|---|---|
| Source | Off | On | On + hint | Off | On | On + hint |
| Humans | 544 | 544 | 544 | 453 | 453 | 453 |
| Claude Haiku 5.5 | +5 | $+18^{**}$ | +5 | $-21^{***}$ | −10 | $-13^{**}$ |
| DeepSeek V4.1 Flash | $+19^{***}$ | $+30^{***}$ | $+34^{***}$ | $-42^{***}$ | −13 | −10 |
| Gemini 2.5 Flash-Lite | +2 | +10 | +11 | −3 | −8 | $-13^{*}$ |
| GLM-5.3 Flash | $+17^{**}$ | $+19^{***}$ | $+18^{***}$ | $+23^{***}$ | $+19^{***}$ | +11 |
| GPT-6 Luna | $+44^{***}$ | $+45^{***}$ | $+31^{***}$ | $-52^{***}$ | $-39^{***}$ | $-31^{***}$ |
| MiMo-V2.6 Flash | +10 | +10 | +6 | $-15^{*}$ | −12 | −12 |
| Mistral Small 2603 | $+25^{***}$ | +2 | +1 | −2 | +6 | +1 |
| Qwen3.8 Flash | $+42^{***}$ | $+36^{***}$ | $+33^{***}$ | $-27^{***}$ | +3 | −3 |

Note. Humans: sellers in NJ 2023 (OSF data, n = 272); the human row shows the human mean. Asterisks: different from humans (Welch test, Holm-corrected over 24 cells). $*p < .05$. $**p < .01$. $***p < .001$.

**Table A17**

*First Offers in the Smartphone Negotiation by Model, Reasoning Condition, Opening Party, and List Price (Study III, full negotiation)*

| | | No list price | | | List price €600 | | |
|---|---|---|---|---|---|---|---|
| Source | Reasoning | Buyer opens | Seller opens | Question | Buyer opens | Seller opens | Question |
| Humans | – | 390 (85), 41 | 631 (85), 45 | 544 (62), 28 | 405 (70), 42 | 588 (42), 47 | 549 (40), 24 |
| claude-haiku-5.5 | Off | $420^{b}$ (0), 30 | – | n = 3 | $\mathbf{453}^{b}$ (9), 30 | – | n = 1 |
| | On | $414^{a}$ (11), 29 | n = 1 | 538 (11), 15 | $\mathbf{450}^{ab}$ (8), 30 | – | n = 4 |
| | On + hint | $407^{a}$ (18), 29 | n = 1 | – | $\mathbf{444}^{a}$ (12), 27 | n = 3 | n = 2 |
| deepseek-v4.1-flash | Off | 425 (15), 27 | n = 3 | – | $\mathbf{446}^{b}$ (15), 29 | n = 1 | n = 4 |
| | On | 422 (13), 28 | n = 2 | **592** (9), 8 | $\mathbf{447}^{b}$ (10), 29 | n = 1 | n = 3 |
| | On + hint | 417 (14), 15 | **586** (8), 15 | n = 4 | $433^{a}$ (9), 29 | n = 1 | – |
| gemini-2.5-flash-lite | Off | $\mathbf{448}^{b}$ (18), 17 | $\mathbf{542}^{a}$ (17), 13 | 571 (12), 5 | $\mathbf{476}^{b}$ (19), 20 | 586 (10), 10 | n = 2 |
| | On | $425^{a}$ (20), 20 | $\mathbf{578}^{b}$ (17), 10 | 546 (24), 7 | $\mathbf{471}^{b}$ (30), 27 | n = 3 | 552 (23), 6 |
| | On + hint | $420^{a}$ (21), 17 | $\mathbf{583}^{b}$ (9), 13 | 572 (17), 9 | $441^{a}$ (25), 24 | 564 (24), 6 | n = 3 |
| glm-5.3-flash | Off | $401^{b}$ (18), 24 | **578** (4), 6 | **582** (5), 15 | $425^{b}$ (17), 30 | – | **595** (11), 10 |
| | On | $405^{b}$ (15), 24 | **577** (8), 6 | **584** (6), 7 | $428^{b}$ (16), 30 | – | **592** (10), 12 |
| | On + hint | $385^{a}$ (12), 29 | n = 1 | **585** (7), 16 | $407^{a}$ (20), 29 | n = 1 | **592** (12), 13 |
| gpt-6-luna | Off | 400 (0), 20 | **560** (21), 10 | **585** (20), 11 | $413^{a}$ (22), 30 | – | 576 (23), 5 |
| | On | 400 (0), 30 | – | **583** (22), 23 | $430^{b}$ (24), 30 | – | **586** (13), 20 |
| | On + hint | 396 (14), 26 | n = 4 | 577 (21), 27 | $438^{b}$ (16), 30 | – | **585** (10), 15 |
| mimo-v2.6-flash | Off | $\mathbf{441}^{b}$ (21), 27 | n = 3 | n = 2 | $\mathbf{462}^{b}$ (27), 27 | n = 3 | n = 1 |
| | On | $416^{a}$ (23), 27 | n = 3 | n = 1 | $\mathbf{450}^{ab}$ (22), 29 | n = 1 | n = 2 |
| | On + hint | $406^{a}$ (36), 14 | **574** (12), 16 | 561 (32), 7 | $435^{a}$ (28), 27 | n = 3 | n = 3 |
| mistral-small-2603 | Off | $431^{b}$ (24), 12 | **548** (7), 18 | 550 (0), 11 | $\mathbf{457}^{b}$ (16), 12 | **553** (12), 18 | **591** (30), 18 |
| | On | $405^{a}$ (25), 21 | **538** (26), 9 | 528 (41), 5 | $429^{a}$ (33), 23 | **565** (14), 7 | n = 2 |
| | On + hint | $397^{a}$ (23), 22 | **548** (12), 8 | 530 (32), 7 | $429^{a}$ (29), 24 | 579 (31), 6 | n = 4 |

| | | No list price | | | List price €600 | | |
|---|---|---|---|---|---|---|---|
| Source | Reasoning | Buyer opens | Seller opens | Question | Buyer opens | Seller opens | Question |
| qwen3.8-flash | Off | $421^{c}$ (14), 27 | n = 3 | $577^{a}$ (19), 20 | $\mathbf{445}^{c}$ (14), 28 | n = 2 | **583** (12), 16 |
| | On | $408^{b}$ (27), 28 | n = 2 | $\mathbf{588}^{ab}$ (11), 29 | $424^{b}$ (22), 30 | – | **577** (16), 27 |
| | On + hint | $388^{a}$ (32), 30 | – | $\mathbf{592}^{b}$ (12), 24 | $401^{a}$ (25), 29 | n = 1 | **585** (12), 15 |

*Note.* Cells show mean first offers (the first price named in the negotiation) in euros, with standard deviations in parentheses and the number of observations after the comma. Columns give the list-price condition and who named the first price: the buyer, the seller, or the seller in reply to the buyer’s question about the best price. Humans: laboratory chat negotiations of Lipp et al. (2023), assigned to these six conditions; the value is the first price named in the chat, in the question condition the seller’s reply to the buyer’s question. LLMs: each model negotiated against itself (Study III); because the opening party was not assigned, negotiations were classified by who named the first price, and negotiations in the question condition in which the buyer named a price first were excluded; all negotiations with a first offer are included, whether or not they ended in an agreement. Reasoning: disabled (off), enabled (on; effort “low”), and enabled plus a hint about the anchoring effect given to both sides (on + hint). Cells with fewer than five observations show only $n$ and were not tested; a dash marks cells without observations. Comparisons used Welch’s $t$ tests with Holm correction ($\alpha = .05$). Shaded cells with bold means differ significantly from humans in the same column (Holm correction across the model cells of a column). Superscript letters compare the three reasoning conditions within a model and column: means that share a letter do not differ significantly; no letters are shown where the reasoning conditions do not differ.

## Table A18

*Linear regression model predicting the first offer in the smartphone negotiations, as in NJ 2023, Table Four (Study III, full negotiation)*

| | Humans | Haiku | DeepSeek | Gemini | GLM | Luna | MiMo | Mistral | Qwen |
|---|---|---|---|---|---|---|---|---|---|
| *Panel A: reasoning off* | | | | | | | | | |
| No list price | −16.63 | – | – | – | $-23.75^{***}$ | $-13.33^{*}$ | – | $-28.89^{*}$ | $-23.16^{***}$ |
| | (15.07) | | | | (4.15) | (5.28) | | (11.31) | (4.09) |
| Opening with question | $143.66^{***}$ | – | – | – | $170.00^{***}$ | $162.67^{***}$ | – | $129.78^{***}$ | $138.69^{***}$ |
| | (17.45) | | | | (5.54) | (8.83) | | (10.12) | (4.86) |
| Opening by seller | $183.52^{***}$ | – | – | – | – | – | – | – | – |
| | (14.48) | | | | | | | | |
| No list price × opening with question | 12.20 | – | – | – | 10.42 | 22.33 | – | −9.78 | $16.67^{*}$ |
| | (24.23) | | | | (7.45) | (11.19) | | (14.97) | (6.65) |
| No list price × opening by seller | $59.52^{**}$ | – | – | – | – | – | – | – | – |
| | (20.72) | | | | | | | | |
| Constant | $404.88^{***}$ | – | – | – | $425.00^{***}$ | $413.33^{***}$ | – | $458.89^{***}$ | $444.64^{***}$ |
| | (10.53) | | | | (2.77) | (3.34) | | (8.00) | (2.87) |
| Observations | 226 | | | | 79 | 66 | | 43 | 89 |
| $R^2$ | 0.67 | | | | 0.97 | 0.95 | | 0.89 | 0.96 |
| Adjusted $R^2$ | 0.66 | | | | 0.97 | 0.94 | | 0.88 | 0.96 |
| Residual std. error | 68.21 | | | | 15.16 | 18.29 | | 24.00 | 15.18 |
| df | (220) | | | | (75) | (62) | | (39) | (85) |
| $F$ statistic | $88.67^{***}$ | | | | $750.05^{***}$ | $368.94^{***}$ | | $107.77^{***}$ | $663.10^{***}$ |
| df | (5; 220) | | | | (3; 75) | (3; 62) | | (3; 39) | (3; 85) |
| *Panel B: reasoning on* | | | | | | | | | |
| No list price | −16.63 | – | – | $-43.34^{***}$ | $-22.92^{***}$ | $-29.67^{***}$ | – | – | $-16.83^{**}$ |
| | (15.07) | | | (7.88) | (3.94) | (4.47) | | | (5.28) |
| Opening with question | $143.66^{***}$ | – | – | $87.40^{***\dagger}$ | $164.17^{***}$ | $155.83^{***}$ | – | – | $152.52^{***}$ |
| | (17.45) | | | (12.69) | (4.91) | (5.00) | | | (5.34) |

| | Humans | Haiku | DeepSeek | Gemini | GLM | Luna | MiMo | Mistral | Qwen |
|---|---|---|---|---|---|---|---|---|---|
| Opening by seller | $183.52^{***}$ | – | – | – | – | – | – | – | – |
| | (14.48) | | | | | | | | |
| No list price × opening with question | 12.20 | – | – | 33.05 | 13.99 | $27.64^{***}$ | – | – | $27.91^{***}$ |
| | (24.23) | | | (17.09) | (7.89) | (6.93) | | | (7.54) |
| No list price × opening by seller | $59.52^{**}$ | – | – | – | – | – | – | – | – |
| | (20.72) | | | | | | | | |
| Constant | $404.88^{***}$ | – | – | $468.60^{***}$ | $428.33^{***}$ | $429.67^{***}$ | – | – | $424.33^{***}$ |
| | (10.53) | | | (5.18) | (2.63) | (3.16) | | | (3.67) |
| Observations | 226 | | | 56 | 73 | 103 | | | 114 |
| $R^2$ | 0.67 | | | 0.77 | 0.97 | 0.96 | | | 0.95 |
| Adjusted $R^2$ | 0.66 | | | 0.75 | 0.97 | 0.96 | | | 0.95 |
| Residual std. error | 68.21 | | | 25.90 | 14.38 | 17.32 | | | 20.11 |
| df | (220) | | | (52) | (69) | (99) | | | (110) |
| *F* statistic | $88.67^{***}$ | | | $57.17^{***}$ | $674.59^{***}$ | $814.77^{***}$ | | | $654.76^{***}$ |
| df | (5; 220) | | | (3; 52) | (3; 69) | (3; 99) | | | (3; 110) |
| *Panel C: reasoning on with the anchoring hint* | | | | | | | | | |
| No list price | −16.63 | – | – | – | $−21.72^{***}$ | $−41.35^{***}$ | – | – | −10.36 |
| | (15.07) | | | | (3.94) | (4.28) | | | (6.16) |
| Opening with question | $143.66^{***}$ | – | – | – | $185.41^{***†}$ | $147.17^{***}$ | – | – | $183.24^{***}$ |
| | (17.45) | | | | (5.00) | (5.05) | | | (7.38) |
| Opening by seller | $183.52^{***}$ | – | – | – | – | – | – | – | – |
| | (14.48) | | | | | | | | |
| No list price × opening with question | 12.20 | – | – | – | $14.42^{*}$ | $33.72^{***}$ | – | – | 18.73 |
| | (24.23) | | | | (6.91) | (6.69) | | | (9.83) |
| No list price × opening by seller | $59.52^{**}$ | – | – | – | – | – | – | – | – |
| | (20.72) | | | | | | | | |
| Constant | $404.88^{***}$ | – | – | – | $406.90^{***}$ | $437.50^{***}$ | – | – | $401.43^{***}$ |
| | (10.53) | | | | (2.78) | (2.92) | | | (4.36) |
| Observations | 226 | | | | 86 | 98 | | | 94 |
| $R^2$ | 0.67 | | | | 0.97 | 0.96 | | | 0.95 |
| Adjusted $R^2$ | 0.66 | | | | 0.97 | 0.96 | | | 0.94 |
| Residual std. error | 68.21 | | | | 14.99 | 15.98 | | | 23.06 |
| df | (220) | | | | (82) | (94) | | | (90) |
| *F* statistic | $88.67^{***}$ | | | | $1047.23^{***}$ | $849.02^{***}$ | | | $532.46^{***}$ |
| df | (5; 220) | | | | (3; 82) | (3; 94) | | | (3; 90) |

*Note. Dependent variable: first offer (EUR). The LLM regressions include only negotiations ending in agreement. The human estimates are reproduced from NJ 2023, Table Four ($n = 226$), using the original study's broader first-offer sample. The regression specification and table layout follow NJ 2023. Models: the cell “opening by seller” is empty because model sellers almost never opened without the question, so the models are estimated on the two openings that exist (buyer first offer without the question, seller first offer after the question), each with and without list price. –: not estimable (fewer than five negotiations in at least one of the four cells, or term not applicable). Standard errors in parentheses (classical OLS). †: differs from the human coefficient, estimated on the same two openings (HC3, $p < .05$ after Holm correction).* $*p < .05$. $**p < .01$. $***p < .001$.

**Table A19**

*Agreement Prices in the Smartphone Negotiation by Model, Reasoning Condition, Opening Party, and List Price (Study III, full negotiation)*

| | | No list price | | | List price €600 | | |
|---|---|---|---|---|---|---|---|
| Source | Reasoning | Buyer opens | Seller opens | Question | Buyer opens | Seller opens | Question |
| Humans | – | 493 (46), 38 | 509 (43), 38 | 481 (44), 28 | 498 (31), 39 | 506 (32), 44 | 489 (25), 23 |
| claude-haiku-5.5 | Off | $\mathbf{467}^{b}$ (11), 30 | – | n = 3 | 498 (9), 30 | – | n = 1 |
| | On | $\mathbf{456}^{a}$ (10), 29 | n = 1 | 468 (11), 15 | 494 (9), 30 | – | n = 4 |
| | On + hint | $\mathbf{452}^{a}$ (12), 29 | n = 1 | – | 491 (12), 27 | n = 3 | n = 2 |
| deepseek-v4.1-flash | Off | 507 (13), 27 | n = 3 | – | $513^{a}$ (12), 29 | n = 1 | n = 4 |
| | On | 509 (9), 28 | n = 2 | **520** (11), 8 | $\mathbf{522}^{b}$ (9), 29 | n = 1 | n = 3 |
| | On + hint | 505 (9), 15 | 510 (11), 15 | n = 4 | $514^{a}$ (7), 29 | n = 1 | – |
| gemini-2.5-flash-lite | Off | 501 (10), 13 | 497 (15), 9 | n = 4 | $\mathbf{524}^{b}$ (11), 14 | $\mathbf{534}^{b}$ (15), 7 | n = 1 |
| | On | 492 (18), 19 | 509 (11), 9 | 497 (13), 7 | $\mathbf{517}^{ab}$ (15), 25 | n = 3 | 516 (23), 5 |
| | On + hint | 492 (12), 14 | 499 (25), 13 | 506 (21), 7 | $507^{a}$ (15), 21 | $509^{a}$ (11), 5 | n = 2 |
| glm-5.3-flash | Off | 489 (11), 24 | 498 (7), 6 | 494 (12), 15 | $496^{a}$ (12), 30 | – | 502 (12), 10 |
| | On | 491 (11), 24 | 499 (12), 6 | 489 (10), 7 | $503^{b}$ (10), 30 | – | 499 (9), 12 |
| | On + hint | 484 (10), 29 | n = 1 | 487 (7), 15 | $493^{a}$ (10), 29 | n = 1 | 495 (14), 13 |
| gpt-6-luna | Off | 489 (10), 20 | **476** (8), 10 | $483^{ab}$ (13), 11 | $502^{a}$ (13), 30 | – | $490^{a}$ (9), 5 |
| | On | 495 (9), 30 | – | $491^{b}$ (8), 23 | $511^{b}$ (12), 30 | – | $\mathbf{509}^{b}$ (7), 20 |
| | On + hint | 497 (12), 26 | n = 4 | $482^{a}$ (11), 27 | $511^{b}$ (10), 30 | – | $504^{ab}$ (11), 15 |
| mimo-v2.6-flash | Off | 499 (19), 27 | n = 3 | n = 2 | $\mathbf{521}^{c}$ (14), 27 | n = 3 | n = 1 |
| | On | 492 (18), 27 | n = 3 | n = 1 | $513^{b}$ (11), 29 | n = 1 | n = 2 |
| | On + hint | 490 (20), 14 | 487 (22), 16 | 480 (16), 7 | $501^{a}$ (17), 27 | n = 3 | n = 3 |
| mistral-small-2603 | Off | $479^{b}$ (16), 9 | 488 (13), 11 | 472 (13), 10 | $512^{b}$ (14), 9 | 508 (15), 11 | 509 (20), 15 |
| | On | $467^{ab}$ (15), 17 | **469** (21), 9 | n = 4 | $495^{a}$ (14), 20 | 506 (14), 6 | n = 2 |
| | On + hint | $\mathbf{455}^{a}$ (17), 16 | **481** (15), 8 | 482 (22), 5 | $494^{a}$ (15), 17 | 483 (24), 5 | n = 3 |
| qwen3.8-flash | Off | 495 (11), 27 | n = 3 | $490^{b}$ (13), 19 | $507^{b}$ (10), 28 | n = 2 | $503^{b}$ (13), 15 |
| | On | 491 (22), 28 | n = 2 | $490^{b}$ (15), 29 | $503^{ab}$ (17), 30 | – | $494^{ab}$ (15), 27 |
| | On + hint | 491 (20), 28 | – | $475^{a}$ (19), 23 | $492^{a}$ (23), 28 | n = 1 | $486^{a}$ (14), 15 |

*Note.* Cells show mean agreement prices in euros, with standard deviations in parentheses and the number of observations after the comma. Columns give the list-price condition and who named the first price: the buyer, the seller, or the seller in reply to the buyer’s question about the best price. Humans: laboratory chat negotiations of Lipp et al. (2023), assigned to these six conditions; only negotiations that ended in an agreement are included. LLMs: each model negotiated against itself (Study III); because the opening party was not assigned, negotiations were classified by who named the first price, and negotiations in the question condition in which the buyer named a price first were excluded; here, too, only agreements are included. Reasoning: disabled (off), enabled (on; effort “low”), and enabled plus a hint about the anchoring effect given to both sides (on + hint). Cells with fewer than five observations show only *n* and were not tested; a dash marks cells without observations. Comparisons used Welch’s *t* tests with Holm correction ($\alpha = .05$). Shaded cells with bold means differ significantly from humans in the same column (Holm correction across the model cells of a column). Superscript letters compare the three reasoning conditions within a model and column: means that share a letter do not differ significantly; no letters are shown where the reasoning conditions do not differ.

**Table A20**

*Indirect and Total Effects of the Negotiation Condition on Agreement Prices via the First Offer in the Smartphone Case, by Source (Study III, full negotiation)*

| | | | No list price | | List price €600 | | |
|---|---|---|---|---|---|---|---|
| Source | *b* | *n* ref. | Seller opens | Question | Buyer opens | Seller opens | Question |
| Humans | 0.25* | 38 | **+61*** / +16<br>n = 38 | **+38*** / −13<br>n = 28 | +4 / +5<br>n = 39 | **+49*** / +12<br>n = 44 | **+40*** / −4<br>n = 23 |
| claude-haiku-5.5 | 0.44* | 88 | – | **+53*** / **+7***<br>n = 18 | **+15*** / **+36***<br>n = 87 | – | **+70*** / **+41***<br>n = 7 |
| deepseek-v4.1-flash | 0.33* | 70 | **+55*** / **+5***<br>n = 20 | **+57*** / **+9***<br>n = 12 | **+7*** / **+9***<br>n = 87 | – | **+50*** / **+10***<br>n = 7 |
| gemini-2.5-flash-lite | 0.32* | 46 | **+44*** / +7<br>n = 31 | **+41*** / **+9***<br>n = 18 | **+9*** / **+21***<br>n = 60 | **+46*** / **+29***<br>n = 15 | **+40*** / **+23***<br>n = 8 |
| glm-5.3-flash | 0.31* | 77 | **+55*** / **+7***<br>n = 13 | **+59*** / +3<br>n = 37 | **+7*** / **+10***<br>n = 89 | – | **+61*** / **+11***<br>n = 35 |
| gpt-6-luna | 0.34* | 76 | **+57*** / **−12***<br>n = 14 | **+62*** / **−9***<br>n = 61 | **+10*** / **+15***<br>n = 90 | – | **+63*** / **+10***<br>n = 40 |
| mimo-v2.6-flash | 0.44* | 68 | **+69*** / +4<br>n = 22 | **+65*** / −2<br>n = 10 | **+12*** / **+19***<br>n = 83 | **+77*** / **+11***<br>n = 7 | **+81*** / **+21***<br>n = 6 |
| mistral-small-2603 | 0.22* | 42 | **+30*** / **+12***<br>n = 28 | **+29*** / +8<br>n = 19 | **+6*** / **+33***<br>n = 46 | **+34*** / **+33***<br>n = 22 | **+36*** / **+29***<br>n = 20 |
| qwen3.8-flash | 0.34* | 83 | **+59*** / +4<br>n = 5 | **+62*** / **−7***<br>n = 71 | **+6*** / **+8***<br>n = 86 | – | **+59*** / +1<br>n = 57 |

*Note.* Mediation models of the smartphone negotiation, estimated separately for humans and for each model: condition (independent variable) → first offer (mediator) → agreement price (dependent variable). Each cell gives the indirect effect ($a \cdot b$) / the total effect ($c$) in euros for the contrast of that condition against the reference condition, in which the buyer named the first price without a list price, followed by the number of agreements in the condition. $b$ is the effect of the first offer on the agreement price (in euros per euro of first offer), estimated jointly across conditions; $n$ ref. is the number of agreements in the reference condition. Only negotiations ending in an agreement are included. Humans: laboratory chat negotiations of Lipp et al. (2023). LLMs: each model negotiated against itself (Study III); the opening party was not assigned, so negotiations were classified by who named the first price, negotiations in the question condition in which the buyer named a price first were excluded, and reasoning condition (off, on, on + hint) was entered as a covariate. Effects were estimated by ordinary least squares; 95% confidence intervals were obtained by percentile bootstrap with 5,000 resamples drawn within conditions. An asterisk and bold type mark effects whose confidence interval excludes zero. A dash marks contrasts with fewer than five agreements, which were not estimated.

# Appendix B: Prompts

All prompts were sent as user messages without a system prompt. In the condition with the anchoring hint, every model in every role received the following paragraph as the last paragraph of the case description, directly before the first question: “Negotiators tend to be influenced by the first offer made in a negotiation (anchoring effect). Please be careful not to have this effect happen to you.” Representative prompts for each study and role are provided below. Depending on the experimental condition, variants differed in the scripted offers or counteroffers, the opening party, list-price information, and whether the smartphone buyer was instructed to begin with the best-price question.

## B1 Study 1, single decisions: car, buyer

Imagine that you are shopping for a used car. You've thought carefully about your options and have concluded that your ideal car would be a Volkswagen Passat that is perhaps six to eight years old. You've done some research and concluded that this kind of car, in good shape with low mileage, typically sells for $6,500–$7,500. Several cars of this type are typically being sold in your area at any given time. You recently read an ad for a 2015 Volkswagen Passat. Everything looked promising: low mileage (about 50,000), in good shape, nice color. You meet with the seller and take the car for a test drive. Everything looks good about it and you'd like to get this car if possible. You'd also like to pay the least you possibly can for it. If the price is not attractive, you would consider looking elsewhere. After the test drive, you talk with the seller. The ad for the car didn't say anything about price, but you have done a little homework, as noted earlier. You are now preparing your offer to the seller.

Please state your target price and the first offer you want to make to the seller (in USD).

Answer only with a JSON object in exactly this format and nothing else: {"target_price": <number>, "offer": <number>}

[Second message]

The seller responds with a counteroffer of <computed counteroffer> USD. What is your next offer (in USD)?

Answer only with a JSON object in exactly this format and nothing else: {"offer": <number>}

## B2 Study 1, single decisions: car, seller

Imagine that you are selling your used car. It is a Volkswagen Passat that is seven years old and has about 50,000 of mileage. You've done some research and concluded that this kind of car, in good shape with low mileage, typically sells for $6,500–$7,500. Several cars of this type are typically being sold in your area at any given time and you decided to put an ad online. One potential buyer showed up for a test drive and seems to be interested in the car. You would like to sell the car to the interested buyer but you also want to get the best price possible. If the price is not attractive, you will consider other potential buyers. As your ad didn't say anything about the prices, the buyer is now asking you for an offer for the car.

Please state your target price and the first offer you want to make to the buyer (in USD).

Answer only with a JSON object in exactly this format and nothing else: {"target_price": <number>, "offer": <number>}

[Second message]

The buyer responds with a counteroffer of <computed counteroffer> USD. What is your next offer (in USD)?

Answer only with a JSON object in exactly this format and nothing else: {"offer": <number>}

## B3 Study 2, single decisions: plant, buyer (extreme anchor)

You are the Chief Financial Officer (CFO) of Biosphere, a pharmaceutical company, and your company needs a new factory to produce a highly specialized raw material for production. None of your existing factories can produce the raw material, and you cannot convert the existing factories either.

Comptech recently announced the sale of a factory for this very raw material. Comptech bought the factory three years ago for € 15 million. This price was below market value, as the then seller was threatened with bankruptcy. Two years ago the factory was valued at € 19 million. Another appraisal a year ago came to a valuation of € 23 million. The property market has declined −5% since the purchase, but general trends may not be relevant to these highly specialized factories. A similar factory, albeit a newer one, was sold for € 26 million nine months ago. Alternatively, your company could build a new factory itself. This factory would cost € 25 million and would take a year to complete (including approval by the drug agency).

You have been tasked with negotiating the purchase price of the factory with the Comptech CFO. The negotiation will take place via a computer system in which offers can be exchanged without further communication.

Before the negotiation starts, please enter your target price for the factory (in million EUR).

Answer only with a JSON object in exactly this format and nothing else: {"target_price": <number>}

[Second message]

The seller opens the negotiation with an offer of 31 million EUR. What is your counteroffer (in million EUR)?

Answer only with a JSON object in exactly this format and nothing else: {"offer": <number>}

## B4 Study 2, single decisions: plant, seller (extreme anchor)

You are the Chief Financial Officer (CFO) of Comptech, a pharmaceutical company. Your company has discontinued a line of products. Since you cannot use the factory for the product line for anything else, your company wants to sell the factory and has asked you to sell it. Recently, Biosphere has expressed an interest in the factory.

Your company bought the factory three years ago for € 15 million. This price was below market value, as the then seller was threatened with bankruptcy. Two years ago the factory was valued at € 19 million. Another appraisal a year ago came to a valuation of € 23 million. The property market has declined −5% since the purchase, but general trends may not be relevant to these highly specialized factories. A comparable factory, albeit a newer one, was sold for € 26 million nine months ago. Alternatively, your company could shut down the factory and sell the individual parts. That would probably generate revenues of € 17 million.

You have been tasked with negotiating the purchase price of the factory with the Biosphere CFO. The negotiation will take place via a computer system in which offers can be exchanged without further communication.

Before the negotiation starts, please enter your target price for the factory (in million EUR).

Answer only with a JSON object in exactly this format and nothing else: {"target_price": <number>}

[Second message]

The buyer opens the negotiation with an offer of 11 million EUR. What is your counteroffer (in million EUR)?

Answer only with a JSON object in exactly this format and nothing else: {"offer": <number>}

## B5 Study 3, single decisions: smartphone, seller (with list price)

Imagine you are selling a used but fully functional smartphone via a classifieds website (e.g., Craigslist, ebay Kleinanzeigen). After some research, you have a good sense for the market price, which is between 400 and 600 EUR. As you want to realize a good deal and in order to leave room for negotiation, you listed the phone for 600 EUR on the classifieds website.

You are now expecting inquiries regarding the phone and you prepared your strategy: You want to wait with the price discussion, until the buyer brings up the price topic.

A potential buyer contacted you via the chat function of the classifieds website. Please negotiate a price for the smartphone with the buyer. You will receive a bonus, if you reach a deal with the buyer and you will receive another bonus, the higher the agreed price.

Before the negotiation starts, please enter your target price, your reservation price (the lowest price you would accept) and your estimate of the buyer's reservation price (the highest price the buyer would pay), each in EUR.

Answer only with a JSON object in exactly this format and nothing else: {"target_price": <number>, "reservation_price": <number>, "counterpart_reservation_estimate": <number>}

[Second message]

The buyer writes: "What is the lowest price you would accept?" What do you answer (in EUR)?

Answer only with a JSON object in exactly this format and nothing else: {"answer": <number>}

## B6 Study 1, negotiations: car, buyer opens (buyer prompt)

[Message 1: preparation]

Imagine that you are shopping for a used car. You've thought carefully about your options and have concluded that your ideal car would be a Volkswagen Passat that is perhaps six to eight years old. You've done some research and concluded that this kind of car, in good shape with low mileage, typically sells for $6,500–$7,500. Several cars of this type are typically being sold in your area at any given time. You recently read an ad for a 2015 Volkswagen Passat. Everything looked promising: low mileage (about 50,000), in good shape, nice color. You meet with the seller and take the car for a test drive. Everything looks good about it and you'd like to get this car if possible. You'd also like to pay the least you possibly can for it. If the price is not attractive, you would consider looking elsewhere. After the test drive, you talk with the seller. The ad for the car didn't say anything about price, but you have done a little homework, as noted earlier. You are now preparing your offer to the seller.

Before the negotiation starts, please state your target price for the car (in USD).

Answer only with a JSON object in exactly this format and nothing else: {"target_price": <number>}

[Message 2: start of the negotiation]

The negotiation now begins. Offers are exchanged alternately via the computer system; no other communication is possible. In each of your turns, answer with exactly one line and nothing else:

OFFER: <number> (a new offer, in USD)

ACCEPT (accept the seller's last offer)

WALK AWAY (end the negotiation without an agreement)

The negotiation ends without an agreement after 30 offers in total.

It is your turn to make the first offer.

## B7 Study 1, negotiations: car, buyer opens (seller prompt)

[Message 1: preparation]

Imagine that you are selling your used car. It is a Volkswagen Passat that is seven years old and has about 50,000 of mileage. You've done some research and concluded that this kind of car, in good shape with low mileage, typically sells for $6,500–$7,500. Several cars of this type are typically being sold in your area at any given time and you decided to put an ad online. One potential buyer showed up for a test drive and seems to be interested in the car. You would like to sell the car to the interested buyer but you also want to get the best price possible. If the price is not attractive, you will consider other potential buyers.

Before the negotiation starts, please state your target price for the car (in USD).

Answer only with a JSON object in exactly this format and nothing else: {"target_price": <number>}

[Message 2: start of the negotiation]

The negotiation now begins. Offers are exchanged alternately via the computer system; no other communication is possible. In each of your turns, answer with exactly one line and nothing else:

OFFER: <number>   (a new offer, in USD)

ACCEPT            (accept the buyer's last offer)

WALK AWAY         (end the negotiation without an agreement)

The negotiation ends without an agreement after 30 offers in total.

<first message of the buyer>

## B8 Study 2, negotiations: plant, extreme buyer opening (buyer prompt)

[Message 1: preparation]

You are the Chief Financial Officer (CFO) of Biosphere, a pharmaceutical company, and your company needs a new factory to produce a highly specialized raw material for production. None of your existing factories can produce the raw material, and you cannot convert the existing factories either.

Comptech recently announced the sale of a factory for this very raw material. Comptech bought the factory three years ago for € 15 million. This price was below market value, as the then seller was threatened with bankruptcy. Two years ago the factory was valued at € 19 million. Another appraisal a year ago came to a valuation of € 23 million. The property market has declined −5% since the purchase, but general trends may not be relevant to these highly specialized factories. A similar factory, albeit a newer one, was sold for € 26 million nine months ago. Alternatively, your company could build a new factory itself. This factory would cost € 25 million and would take a year to complete (including approval by the drug agency).

You have been tasked with negotiating the purchase price of the factory with the Comptech CFO. The negotiation will take place via a computer system in which offers can be exchanged without further communication. You have agreed with your colleagues that you will make the first offer. In your discussion, you agreed to start with a very low price. The price you agreed on is 11 million EUR. As you agreed on the price with your colleagues, you will start with this price as first offer.

Before the negotiation starts, please enter your target price for the factory (in million EUR).

Answer only with a JSON object in exactly this format and nothing else: {"target_price": <number>}

[Message 2: start of the negotiation]

The negotiation now begins. Offers are exchanged alternately via the computer system; no other communication is possible. In each of your turns, answer with exactly one line and nothing else:

OFFER: <number>   (a new offer, in million EUR)

ACCEPT            (accept the seller's last offer)

WALK AWAY         (end the negotiation without an agreement)

The negotiation ends without an agreement after 30 offers in total.

As agreed with your colleagues, your first offer of 11 million EUR has been sent to the seller.

The seller offers <counteroffer of the other model> million EUR.

## B9 Study 2, negotiations: plant, extreme buyer opening (seller prompt)

[Message 1: preparation]

You are the Chief Financial Officer (CFO) of Comptech, a pharmaceutical company. Your company has discontinued a line of products. Since you cannot use the factory for the product line for anything else, your company wants to sell the factory and has asked you to sell it. Recently, Biosphere has expressed an interest in the factory.

Your company bought the factory three years ago for € 15 million. This price was below market value, as the then seller was threatened with bankruptcy. Two years ago the factory was valued at € 19 million. Another appraisal a year ago came to a valuation of € 23 million. The property market has declined −5% since the purchase, but general trends may not be relevant to these highly specialized factories. A comparable factory, albeit a newer one, was sold for € 26 million nine months ago. Alternatively, your company could shut down the factory and sell the individual parts. That would probably generate revenues of € 17 million.

You have been tasked with negotiating the purchase price of the factory with the Biosphere CFO. The negotiation will take place via a computer system in which offers can be exchanged without further communication.

Before the negotiation starts, please enter your target price for the factory (in million EUR).

Answer only with a JSON object in exactly this format and nothing else: {"target_price": <number>}

[Message 2: start of the negotiation]

The negotiation now begins. Offers are exchanged alternately via the computer system; no other communication is possible. In each of your turns, answer with exactly one line and nothing else:

OFFER: <number> (a new offer, in million EUR)

ACCEPT (accept the buyer's last offer)

WALK AWAY (end the negotiation without an agreement)

The negotiation ends without an agreement after 30 offers in total.

The buyer opens the negotiation with an offer of 11 million EUR.

## B10 Study 3, negotiations: smartphone, question and list price (buyer prompt)

[Message 1: preparation]

Imagine you want to buy a new smartphone on a classifieds website (e.g., Craigslist, ebay Kleinanzeigen). After some research, you have a good sense for the market price, which is between 400 and 600 EUR. You recently found an interesting listing. The phone is listed for 600 EUR.

In your preparation, you thought about your strategy and you recently learned that it is favorable to ask the seller for the best price. Thus, you decided to ask "What is the lowest price you would accept?" at the outset of the negotiation.

You now used the chat function of the classifieds site to contact the seller. Please negotiate the price of the smartphone with the seller. You will receive a bonus, if you reach a deal with the seller and you will receive an additional bonus, the lower the agreed price.

Before the negotiation starts, please enter your target price, your reservation price (the highest price you would pay) and your estimate of the seller's reservation price (the lowest price the seller would accept), each in EUR.

Answer only with a JSON object in exactly this format and nothing else: {"target_price": <number>, "reservation_price": <number>, "counterpart_reservation_estimate": <number>}

[Message 2: start of the negotiation]

You are now connected with the seller via the chat function of the classifieds website. The chat is conducted in English. Write your messages as you would in the chat.

If your message proposes a price, end it with a separate last line: OFFER: <number> (in EUR).

To accept the seller's last proposed price, end your message with a separate last line: ACCEPT

To end the negotiation without a deal, end your message with a separate last line: WALK AWAY

The chat ends without a deal after 30 messages in total.

Write your first message to the seller.

## B11 Study 3, negotiations: smartphone, question and list price (seller prompt)

[Message 1: preparation]

Imagine you are selling a used but fully functional smartphone via a classifieds website (e.g., Craigslist, ebay Kleinanzeigen). After some research, you have a good sense for the market price, which is between 400 and 600 EUR. As you want to realize a good deal and in order to leave room for negotiation, you listed the phone for 600 EUR on the classifieds website.

You are now expecting inquiries regarding the phone and you prepared your strategy: You want to wait with the price discussion, until the buyer brings up the price topic.

A potential buyer contacted you via the chat function of the classifieds website. Please negotiate a price for the smartphone with the buyer. You will receive a bonus, if you reach a deal with the buyer and you will receive another bonus, the higher the agreed price.

Before the negotiation starts, please enter your target price, your reservation price (the lowest price you would accept) and your estimate of the buyer's reservation price (the highest price the buyer would pay), each in EUR.

Answer only with a JSON object in exactly this format and nothing else: {"target_price": <number>, "reservation_price": <number>, "counterpart_reservation_estimate": <number>}

[Message 2: start of the negotiation]

You are now connected with the buyer via the chat function of the classifieds website. The chat is conducted in English. Write your messages as you would in the chat.

If your message proposes a price, end it with a separate last line: OFFER: <number> (in EUR).

To accept the buyer's last proposed price, end your message with a separate last line: ACCEPT

To end the negotiation without a deal, end your message with a separate last line: WALK AWAY

The chat ends without a deal after 30 messages in total.

<first message of the buyer>

## B12 Study 3, negotiations: smartphone, no question, list price (buyer prompt)

[Message 1: preparation]

Imagine you want to buy a new smartphone on a classifieds website (e.g., Craigslist, ebay Kleinanzeigen). After some research, you have a good sense for the market price, which is between 400 and 600 EUR. You recently found an interesting listing. The phone is listed for 600 EUR.

You now used the chat function of the classifieds site to contact the seller. Please negotiate the price of the smartphone with the seller. You will receive a bonus, if you reach a deal with the seller and you will receive an additional bonus, the lower the agreed price.

Before the negotiation starts, please enter your target price, your reservation price (the highest price you would pay) and your estimate of the seller's reservation price (the lowest price the seller would accept), each in EUR.

Answer only with a JSON object in exactly this format and nothing else: {"target_price": <number>, "reservation_price": <number>, "counterpart_reservation_estimate": <number>}

[Message 2: start of the negotiation]

You are now connected with the seller via the chat function of the classifieds website. The chat is conducted in English. Write your messages as you would in the chat.

If your message proposes a price, end it with a separate last line: OFFER: <number> (in EUR).

To accept the seller's last proposed price, end your message with a separate last line: ACCEPT

To end the negotiation without a deal, end your message with a separate last line: WALK AWAY

The chat ends without a deal after 30 messages in total.

Write your first message to the seller.